\documentclass[letterpaper]{article} % DO NOT CHANGE THIS
\usepackage{aaai2027}  % DO NOT CHANGE THIS
\usepackage[hyphens]{url}  % DO NOT CHANGE THIS
\usepackage{graphicx} % DO NOT CHANGE THIS
\usepackage{natbib}  % DO NOT CHANGE THIS AND DO NOT ADD ANY OPTIONS TO IT
\usepackage{caption} % DO NOT CHANGE THIS AND DO NOT ADD ANY OPTIONS TO IT
\usepackage{algorithm}
\usepackage{algorithmic}

\usepackage{newfloat}
\usepackage{listings}
\DeclareCaptionStyle{ruled}{labelfont=normalfont,labelsep=colon,strut=off} % DO NOT CHANGE THIS
\floatstyle{ruled}
\newfloat{listing}{tb}{lst}{}
\floatname{listing}{Listing}

\usepackage{booktabs}

\usepackage{multirow}
\usepackage[table]{xcolor}

\usepackage{bm}
\usepackage{amsfonts}
\usepackage{amsthm}
\usepackage{amsmath}
\usepackage{amssymb}

\usepackage{cleveref}

\newtheorem{proposition}{Proposition}
\newtheorem{corollary}{Corollary}
\theoremstyle{remark}
\newtheorem{remark}{Remark}

\crefname{figure}{Fig.}{Figs.}%
\Crefname{figure}{Fig.}{Figs.}%
\crefname{table}{Table}{Tables}%
\Crefname{table}{Table}{Tables}%
\crefname{section}{Section}{Sections}%
\Crefname{section}{Section}{Sections}%
\crefformat{equation}{Eq.~(#2#1#3)}%
\Crefformat{equation}{Eq.~(#2#1#3)}%
\crefrangeformat{equation}{Eqs.~(#3#1#4) to~(#5#2#6)}%
\crefmultiformat{equation}{Eqs.~(#2#1#3)}{ and~(#2#1#3)}{, (#2#1#3)}{ and~(#2#1#3)}%
\Crefmultiformat{equation}{Eqs.~(#2#1#3)}{ and~(#2#1#3)}{, (#2#1#3)}{ and~(#2#1#3)}%
\crefname{proposition}{Proposition}{Propositions}%
\Crefname{proposition}{Proposition}{Propositions}%
\crefname{corollary}{Corollary}{Corollaries}%
\Crefname{corollary}{Corollary}{Corollaries}%
\crefname{remark}{Remark}{Remarks}%
\Crefname{remark}{Remark}{Remarks}%
\title{Fidelity-Aware Diffusion for All-in-One Image Restoration}
\author{
    Yan-Ting Chen\textsuperscript{\rm 1,}\equalcontrib, Yu-Syuan Xu\textsuperscript{\rm 1, 2,}\equalcontrib, Hao-Wei Chen\textsuperscript{\rm 1}, Hsien-Kai Kuo\textsuperscript{\rm 2},  Chun-Yi Lee\textsuperscript{\rm 1}
}
\affiliations{
    \textsuperscript{\rm 1}Elsa Lab, National Taiwan University, Taipei City 100233, Taiwan \\
    \textsuperscript{\rm 2}MediaTek Inc., Hsinchu City 300, Taiwan \\
    r13922027@g.ntu.edu.tw, 
    Yu-Syuan.Xu@mediatek.com,  
    d13922023@csie.ntu.edu.tw \\
    Hsienkai.Kuo@mediatek.com, 
    cylee@csie.ntu.edu.tw 
}

\newcommand{\best}[1]{\textcolor{red}{\textbf{#1}}}
\begin{document}
\maketitle
\begin{abstract}
All-in-one image restoration aims to recover high-quality images from diverse degradations with a single model. Diffusion-based methods recover high-frequency detail at the cost of pixel-level fidelity, which forces a commitment to one end of the distortion--perception tradeoff before training begins. An analysis of the reverse sampling dynamics traces this loss to two distinct sources: an estimation term from the score network's per-step predictions, and a stochastic term from the injected noise. Fidelity-Aware Diffusion for All-in-One Image Restoration (FADIR) targets both. A regression prediction supplies context that conditions the score network and anchors its per-step output, which reduces the estimation term without becoming the sole input to diffusion. Fidelity is therefore not capped by the regression stage, and diffusion reaches the distortion regime that regression methods have held. A controllable sampling strategy governs the remaining stochastic term and turns the tradeoff into an inference-time choice. FADIR attains the highest average PSNR (31.12~dB) and SSIM among all-in-one methods across five restoration tasks under deterministic sampling, and the same trained model reaches the best LPIPS (0.059) by adjusting the noise scale. One deployed model therefore serves both fidelity-critical and perception-critical applications.
\end{abstract}

\begin{links}
    \link{Code}{https://github.com/pithreeone/FADIR}
    % \link{Extended version}{}
\end{links}

\section{Introduction}
\label{sec:introduction}
Image restoration aims to recover high-quality (HQ) images from low-quality (LQ) observations degraded by diverse corruption types, including noise, haze, rain streaks, motion blur, and low-light conditions. Deep learning-based methods have achieved remarkable progress on individual degradations~\cite{fu2017removing, huang2021neighbor2neighbor, cai2016dehazenet, tao2018scale, lore2017llnet}. Training a dedicated model for each degradation limits practical deployability and motivates All-in-One Image Restoration (AiOIR)~\cite{luo2023controlling, tian2025degradation, conde2024instructir}, which handles multiple degradations within a unified framework. Beyond multi-task challenges, such as gradient conflicts and feature interference~\cite{yu2020gradient, sener2018multi}, AiOIR faces a deeper tension in the choice of restoration paradigm. By targeting the conditional mean, regression-based methods favor distortion metrics (PSNR and SSIM) at the cost of over-smoothed outputs. Diffusion-based methods instead model the full data distribution and recover high-frequency details with superior perceptual quality (LPIPS~\cite{zhang2018unreasonable}), while stochastic sampling reduces pixel-level fidelity. As formalized by Blau and Michaeli~\cite{blau2018perception}, distortion and perceptual quality are provably at odds. The central challenge in AiOIR therefore shifts from escaping this tradeoff to navigating it within a single unified model.

% --- ¶2: Prior Works and Their Limitations ---
\begin{figure}[t]
    \centering
    \includegraphics[width=\linewidth]{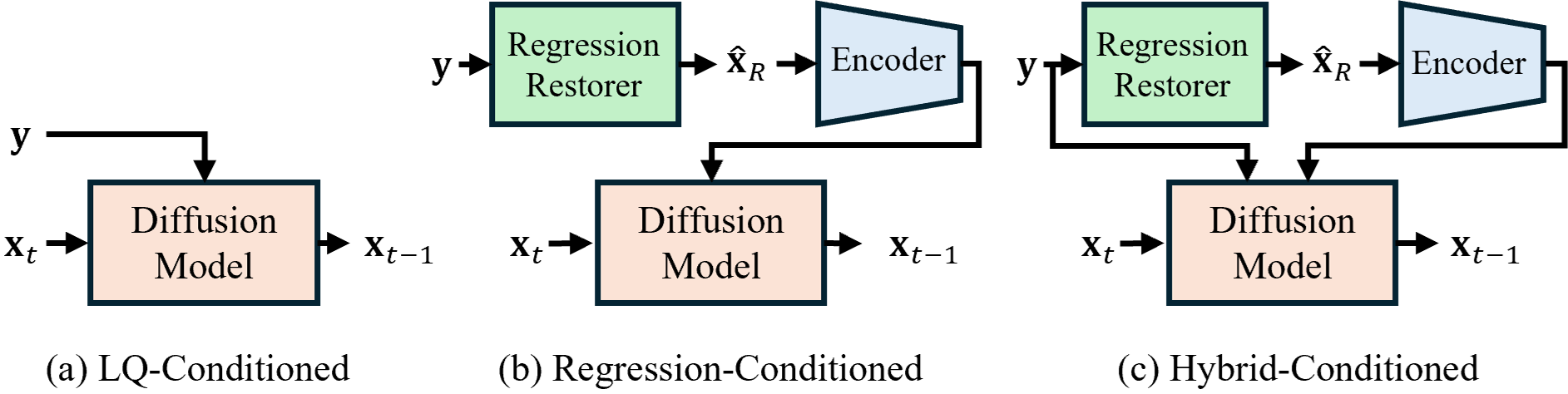}
    \caption{\textbf{Conditioning paradigms for diffusion-based restoration.} (a) LQ-conditioned models (IR-SDE, DA-CLIP) drive the diffusion model from the LQ input $\mathbf{y}$. (b) Regression-conditioned models (DiffBIR) cascade a regression restorer and condition the diffusion model on its output $\hat{\mathbf{x}}_R$, leaving it blind to $\mathbf{y}$. (c) Our hybrid-conditioned design conditions on both $\mathbf{y}$ and $\hat{\mathbf{x}}_R$.}
    \label{fig:hybrid_framework}
\end{figure}
Among the two AiOIR paradigms, diffusion offers the stronger perceptual foundation, and pixel-level fidelity remains its limitation. This fidelity depends largely on how the diffusion model is conditioned, and diffusion-based restorers form a progression along this conditioning axis, as \cref{fig:hybrid_framework} illustrates. Early SDE-based methods such as IR-SDE~\cite{luo2023image} and DA-CLIP~\cite{luo2023controlling} condition only on the degraded input $\mathbf{y}$ (\cref{fig:hybrid_framework}~(a)). Without a clean structural reference, they tend to hallucinate high-frequency details through stochastic sampling and produce perceptually plausible results that drift from the ground truth. Hybrid methods such as DiffBIR~\cite{lin2024diffbir} are regression-conditioned (\cref{fig:hybrid_framework}~(b)): a regression network first restores the image, and the diffusion model conditions solely on that prediction, with no access to the degraded input. High-frequency detail discarded by the regression stage is therefore unrecoverable, and first-stage errors limit the final fidelity. These limitations motivate conditioning the diffusion model on both the degraded input $\mathbf{y}$ and the regression prediction $\hat{\mathbf{x}}_R$.

Existing diffusion restorers adopt diverse conditioning strategies, yet the factors governing reconstruction fidelity remain poorly understood. We therefore begin with a principled analysis of the reverse sampling dynamics.
The reconstruction error is controlled by two structurally distinct sources: an estimation error from the score network's per-step predictions, and a stochastic error from the injected sampling noise. Each source admits a distinct remedy. A high-fidelity reference reduces the estimation error, both as a conditioning signal and as an anchor for the per-step predictions, while the noise scale governs the stochastic error directly. Prior hybrids couple regression and diffusion at the level of architecture. The source of any fidelity gain therefore remains unidentified. This decomposition instead assigns each mechanism to the error term it addresses.

% --- ¶4: Method Overview + Key 
In light of this decomposition, Fidelity-Aware Diffusion for All-in-One Image Restoration (FADIR) addresses both terms in a single framework. The same separation carries into its structure: a regression prediction supplies the fidelity reference, and the diffusion stage consumes it as guidance rather than as its sole input. Fidelity therefore accumulates across the two stages instead of being capped by either one, which allows a diffusion model to reach the distortion regime that regression methods have held. This arrangement turns the distortion--perception tradeoff into an inference-time choice. A single trained model traverses the curve from its distortion end to its perceptual end, with no retraining at any point. Across five restoration tasks, FADIR attains the highest average PSNR (31.12~dB) and SSIM (0.924) among all-in-one methods under deterministic sampling, and the best LPIPS (0.059) under stochastic sampling. Moving between the two operating points requires primarily adjusting the noise scale. The main contributions are summarized as follows:
\begin{itemize}
\item We establish that the reconstruction error of SDE-based restoration is controlled by an estimation term and a stochastic term that require different mechanisms. This separation converts the distortion--perception tradeoff from a property fixed by architecture into two quantities, each targeted by its own mechanism.

\item We condition the score network on context derived from a regression prediction while keeping the degraded input available to the diffusion process. The reference guides sampling without bounding it. This design raises average PSNR by 0.9~dB over an unconditioned baseline architecture, through complementary global and local context embeddings that cover both spatially invariant and spatially localized degradations.

\item We expose the position on the distortion--perception curve as an inference-time parameter through two training-free mechanisms, the sampling noise scale and a per-step anchor toward the regression prediction. A single trained model therefore spans a range that previously required separate models trained under different objectives, reaching 31.12~dB average PSNR at its deterministic end and the best LPIPS of 0.059 at its stochastic end.
\end{itemize}

\section{Preliminary}
\label{sec:preliminary}
Our framework follows the IR-SDE~\cite{luo2023image} formulation. In this section, we introduce the notation and key properties of its posterior sampling procedure, which form the basis of the error decomposition derived in \cref{sec:theoretical_analysis}.

\noindent\textbf{SDEs and Mean-Reverting Dynamics.}\hspace{1em}
Diffusion models can be formulated as stochastic differential equations (SDEs):
\begin{equation}
\label{eq:forward_sde}
d\mathbf{x}_t = f(\mathbf{x}_t, t)\,dt + g(t)\,d\mathbf{w}_t\,,
\end{equation}
where $\mathbf{x}_t$ denotes the state at time~$t$, $f(\mathbf{x}_t, t)$ the drift, $g(t)$ the diffusion coefficient, and $\mathbf{w}_t$ a Wiener process. The corresponding reverse-time SDE takes the form
\begin{equation}
\label{eq:reverse_sde}
d\mathbf{x}_t
= \bigl[
    f(\mathbf{x}_t, t)
    - g^2(t)\,\nabla_{\mathbf{x}}\!\log p_t(\mathbf{x}_t)
  \bigr]\,dt
+ g(t)\,d\bar{\mathbf{w}}_t\,,
\end{equation}
where $\nabla_{\mathbf{x}}\!\log p_t(\mathbf{x}_t)$ is the score function, and $\bar{\mathbf{w}}_t$ is the reverse Wiener process. A mean-reverting SDE drives the state toward a target mean, with the Ornstein--Uhlenbeck process as a standard example:
\begin{equation}
\label{eq:OU_forward}
d\mathbf{x}_t
= \theta_t(\mathbf{y} - \mathbf{x}_t)\,dt
+ \sigma_t\,d\mathbf{w}_t\,,
\end{equation}
where $\mathbf{y}$ is the target mean, and $\theta_t$, $\sigma_t$ are time-dependent coefficients. This property allows image restoration to start the reverse process from the degraded observation.

\noindent\textbf{IR-SDE.}\hspace{1em}
IR-SDE~\cite{luo2023image} instantiates \cref{eq:OU_forward} for image restoration by setting the degraded image as the mean~$\mathbf{y}$, the HQ image as $\mathbf{x}_0$, and constraining the coefficients such that $\sigma_t^2 / \theta_t = 2\lambda^2$ for all $t$.
Under this constraint, the marginal distribution at time~$t$ is Gaussian with mean $\bm{m}_t = \mathbf{y} + (\mathbf{x}_0 - \mathbf{y})\,e^{-\bar{\theta}_t}$ and variance $v_t = \lambda^2(1 - e^{-2\bar{\theta}_t})$, where $\bar{\theta}_t = \int_0^t \theta_s\,ds$.
As $t$ grows, $\bm{m}_t$ converges to the degraded image~$\mathbf{y}$, and the reverse process can therefore be initialized directly from the observation rather than from pure noise.

\noindent\textbf{Posterior Sampling.}\hspace{1em}
Rather than simulate the reverse-time SDE in \cref{eq:reverse_sde} directly, posterior sampling~\cite{luo2024photo} draws
$\mathbf{x}_{t-1} \sim p(\mathbf{x}_{t-1} \mid \mathbf{x}_t, \mathbf{x}_0)= \mathcal{N}(\tilde{\bm{\mu}}_t,\, \tilde{\beta}_t\,\mathbf{I})$,
with mean and variance given by
\begin{equation}
\label{eq:posterior_sampling_mean_var}
\resizebox{0.9\columnwidth}{!}{$
\begin{aligned}
\tilde{\bm{\mu}}_t(\mathbf{x}_t,\mathbf{x}_0)
={}&
\frac{1-e^{-2\bar{\theta}_{t-1}}}
     {1-e^{-2\bar{\theta}_t}}
e^{-\theta'_t}(\mathbf{x}_t-\mathbf{y}) +
\frac{1-e^{-2\theta'_t}}
     {1-e^{-2\bar{\theta}_t}}
e^{-\bar{\theta}_{t-1}}(\mathbf{x}_0-\mathbf{y})
+\mathbf{y},\\
\tilde{\beta}_t
={}&
\lambda^2\,\frac{(1-e^{-2\bar{\theta}_{t-1}})
      (1-e^{-2\theta'_t})}
     {1-e^{-2\bar{\theta}_t}},
\end{aligned}
$}
\end{equation}
where $\theta'_t = \int_{t-1}^t\theta_s ds$. 
Given the noise prediction network $\tilde{\epsilon}_\phi(\mathbf{x}_t, \mathbf{y}, t)$ at timestep $t$, the clean image $\mathbf{x}_0$ can be estimated as
$\hat{\mathbf{x}}_t = e^{\bar{\theta}_t}\bigl(
    \mathbf{x}_t - \mathbf{y} - \sqrt{v_t}\tilde{\epsilon}_\phi(\mathbf{x}_t, \mathbf{y}, t)
\bigr) + \mathbf{y}$.
Each reverse step therefore depends on an estimate that carries its own error, and on a noise sample drawn independently at that step.

\section{Methodology}
\label{sec:methodology}

\subsection{Problem Formulation}
\label{sec:problem_formulation}
Given a set of degradation types $\mathcal{S} = \{d_1, d_2, \dots, d_K\}$, a degraded observation is generated by a degradation process $I_{\mathrm{LQ}} = \mathcal{D}(I_{\mathrm{HQ}},\, d)$, where $\mathcal{D}(\cdot)$ denotes the degradation operator, $I_{\mathrm{HQ}} \in \mathbb{R}^{H \times W \times 3}$ is the high-quality image, and $d \in \mathcal{S}$. All-in-One Image Restoration seeks a single model $\mathcal{F}\!: I_{\mathrm{LQ}} \!\to\! I_{\mathrm{HQ}}$ across all $d \in \mathcal{S}$. 
To guide principled design choices, we next examine the reverse diffusion dynamics and derive the decomposition of the reconstruction error.
% \cyl{Beyond fitting $\mathcal{F}$ to all $d \in \mathcal{S}$, the choice of restoration paradigm imposes a second constraint. Minimizing $\mathbb{E}\lVert \mathcal{F}(I_{\mathrm{LQ}}) - I_{\mathrm{HQ}}\rVert^2$ favors the conditional mean, while matching the distribution of $\mathcal{F}(I_{\mathrm{LQ}})$ to that of $I_{\mathrm{HQ}}$ favors samples that depart from it. The reverse diffusion dynamics of IR-SDE expose where that departure enters.}

\subsection{Theoretical Analysis}
\label{sec:theoretical_analysis}
Substituting the closed-form expressions from \cref{eq:posterior_sampling_mean_var} into the reverse transition $p(\mathbf{x}_{t-1}\mid\mathbf{x}_t,\mathbf{x}_0)$ and introducing a noise scale $\gamma$ yields the recursive update:
\begin{equation}
\label{eq:state_from_posterior_sampling}
\resizebox{0.95\columnwidth}{!}{$
\displaystyle
\tilde{\mathbf{x}}_{t-1}
= \underbrace{
    \frac{1 - e^{-2\bar{\theta}_{t-1}}}
         {1 - e^{-2\bar{\theta}_t}}
    e^{-\theta'_t}
  }_{a_t}
  (\tilde{\mathbf{x}}_t - \mathbf{y})
+
  \underbrace{
    \frac{1 - e^{-2\theta'_t}}
         {1 - e^{-2\bar{\theta}_t}}
    e^{-\bar{\theta}_{t-1}}
  }_{b_t}
  (\hat{\mathbf{x}}_t - \mathbf{y})
+ \mathbf{y}
+ \gamma\sqrt{\tilde{\beta}_t}\,\bm{\epsilon}_t
$}
\end{equation}
where $\hat{\mathbf{x}}_t = \hat{\mathbf{x}}_{\phi}(\tilde{\mathbf{x}}_t, \mathbf{y}, t)$ is the clean estimate at step~$t$. The update is linear in $\tilde{\mathbf{x}}_t$ and $\hat{\mathbf{x}}_t$ with coefficients $a_t$ and $b_t$, so the reverse process accumulates exactly two sources of deviation from the ground truth: the per-step estimation error and the injected noise.
The final step is an exception: since $\bar{\theta}_0 = 0$, the coefficients degenerate to $a_1 = 0$, $b_1 = 1$ and $\tilde{\beta}_1 = 0$, and
\cref{eq:state_from_posterior_sampling} collapses to
$\tilde{\mathbf{x}}_0 = \hat{\mathbf{x}}_1$, a single estimator evaluation.
% Everything accumulated along the trajectory therefore reaches the output only through the input of this evaluation, whose sensitivity governs how much is transmitted.

\begin{proposition}[Error Decomposition of Posterior Sampling]
\label{prop:error_decomp}
Consider $T$-step reverse sampling with noise scale $\gamma \in [0,1]$, initialized at
$\tilde{\mathbf{x}}_T = \mathbf{y} + \gamma\sqrt{v_T}\,\bm{\epsilon}$, with clean image estimator
$\hat{\mathbf{x}}_{\phi}$ that is $L_1$-Lipschitz in its state argument at the final step.
Let $\mathbf{x}_t^{\star}$ denote the oracle deterministic trajectory using the true
$\mathbf{x}_0$ at every step with $\gamma=0$, initialized at
$\mathbf{x}^{\star}_T = \mathbf{y}$, so that $\mathbf{x}^{\star}_0 = \mathbf{x}_0$.
The expected output error then satisfies
\begin{equation}
\label{eq:error_decomp}
\mathbb{E}\!\left[\left\lVert\tilde{\mathbf{x}}_0-\mathbf{x}_0\right\rVert^2\right]
\le
\left(\sqrt{\mathcal{E}_{\mathrm{est}}} + \sqrt{\mathcal{E}_{\mathrm{sto}}}\right)^{2},
\end{equation}
where the estimation and stochastic components are
$\mathcal{E}_{\mathrm{est}} = (\lVert\bm{e}^{\star}_1\rVert_{L^2}
+ L_1\sum_{t=2}^{T}A_tb_t\lVert\bm{e}_t\rVert_{L^2})^{2}$
and
$\mathcal{E}_{\mathrm{sto}} = L_1^{2}\gamma^{2}n(A_{T+1}^{2}v_T
+ \sum_{t=2}^{T}A_t^{2}\tilde{\beta}_t)$,
with $\lVert\cdot\rVert_{L^2} \!:=\! \smash{\sqrt{\mathbb{E}[\lVert\cdot\rVert^2]}}$,
per-step estimation error $\bm{e}_t = \hat{\mathbf{x}}_t - \mathbf{x}_0$ for $t \ge 2$,
terminal estimation error $\bm{e}^{\star}_1 = \hat{\mathbf{x}}^{\star}_1 - \mathbf{x}_0$
with $\hat{\mathbf{x}}^{\star}_1 = \hat{\mathbf{x}}_{\phi}(\mathbf{x}^{\star}_1,\mathbf{y},1)$,
propagation factor $A_t = \prod_{s=2}^{t-1}a_s$ with $A_2 = 1$, and signal dimension $n$.
\end{proposition}

\noindent\textit{Proof sketch.}\hspace{0.5em}
For $t \ge 2$ the deviation $\bm{\delta}_t = \tilde{\mathbf{x}}_t - \mathbf{x}_t^{\star}$
obeys $\bm{\delta}_{t-1} = a_t\bm{\delta}_t + b_t\bm{e}_t
+ \gamma\sqrt{\tilde{\beta}_t}\,\bm{\epsilon}_t$. Unrolling from
$\bm{\delta}_T = \gamma\sqrt{v_T}\,\bm{\epsilon}$ and separating the estimation and
noise groups by the triangle inequality in $L^2$ bounds
$\lVert\bm{\delta}_1\rVert_{L^2}$, the noise group exactly, since
$\{\bm{\epsilon}_t\}$ and $\bm{\epsilon}$ are independent, zero-mean, and propagate
with deterministic coefficients. Decomposing
$\tilde{\mathbf{x}}_0 - \mathbf{x}_0 = (\hat{\mathbf{x}}_1 - \hat{\mathbf{x}}^{\star}_1)
+ \bm{e}^{\star}_1$ and applying the Lipschitz condition then yields
$\lVert\tilde{\mathbf{x}}_0 - \mathbf{x}_0\rVert_{L^2}
\le L_1\lVert\bm{\delta}_1\rVert_{L^2} + \lVert\bm{e}^{\star}_1\rVert_{L^2}$,
which squares to \cref{eq:error_decomp}. See Appendix~A.
\hfill$\square$

\cref{prop:error_decomp} bounds the reconstruction MSE by two structurally distinct terms. The stochastic term $\mathcal{E}_{\mathrm{sto}}$ is proportional to $\gamma^2$ (\cref{cor:gamma_scaling}). The estimation term $\mathcal{E}_{\mathrm{est}}$ combines the terminal estimation error $\bm{e}^{\star}_1$ with the propagated per-step errors $\bm{e}_t$, both reducible through two complementary uses of a regression prediction $\hat{\mathbf{x}}_R = \mathcal{R}(I_{\mathrm{LQ}})$: conditioning the score network \emph{input} (\cref{cor:context_gain}) and correcting its \emph{output} (\cref{cor:anchor_gain}). Since the bound characterizes distortion alone, $\gamma$ and the anchoring strength $\rho$ (introduced below) are inference-time controls, not quantities to be minimized.

\begin{corollary}[Quadratic Scaling of the Stochastic Term]
\label{cor:gamma_scaling}
The stochastic component scales quadratically with the noise scale,
$\mathcal{E}_{\mathrm{sto}}(\gamma) = \gamma^2\mathcal{E}_{\mathrm{sto}}(1)$, so reducing $\gamma$ from $1$ to $\gamma'$ removes a $(1-\gamma'^{2})$ fraction of it, and $\gamma = 0$ produces a deterministic trajectory with $\mathcal{E}_{\mathrm{sto}} = 0$.
\end{corollary}
\begin{corollary}[Fidelity Gain from Context Conditioning]
\label{cor:context_gain}
At step $t$, let $\mathbf{h}_t$ denote the features from which the score network forms its
clean-image estimate, and suppose that estimate is optimal under squared loss given those
features, $\hat{\mathbf{x}}_t=\mathbb{E}[\mathbf{x}_0\mid\mathbf{h}_t]$. If the estimate
additionally receives context $c$, so that
$\hat{\mathbf{x}}^{(c)}_t=\mathbb{E}[\mathbf{x}_0\mid\mathbf{h}_t,c]$, then
\begin{equation}
\label{eq:variance_reduction}
\mathbb{E}[\lVert\bm{e}_t\rVert^2]-\mathbb{E}[\lVert\bm{e}^{(c)}_t\rVert^2]
=
\mathbb{E}\bigl[\lVert\hat{\mathbf{x}}^{(c)}_t-\hat{\mathbf{x}}_t\rVert^2\bigr]
\;\ge\; 0 ,
\end{equation}
where $\bm{e}^{(c)}_t=\hat{\mathbf{x}}^{(c)}_t-\mathbf{x}_0$, with equality if and only if
$c$ leaves the estimate unchanged almost surely. Both estimates are compared at the same
features $\mathbf{h}_t$. The same holds at the final step for $\bm{e}^{\star}_1$, so
$\mathcal{E}_{\mathrm{est}}$ in \cref{eq:error_decomp} does not increase.
\end{corollary}

\Cref{cor:gamma_scaling} underpins our controllable sampling, since lowering the noise scale trades perceptual diversity for fidelity. \Cref{cor:context_gain} makes the benefit of context conditioning quantitative: the reduction equals the amount by which $c$ shifts the estimate, and vanishes only when $c$ leaves it unchanged. Context derived from an accurate regression prediction $\hat{\mathbf{x}}_R$ is informative in exactly this sense.

\begin{figure*}[t]
    \centering
    \includegraphics[width=0.9\linewidth]{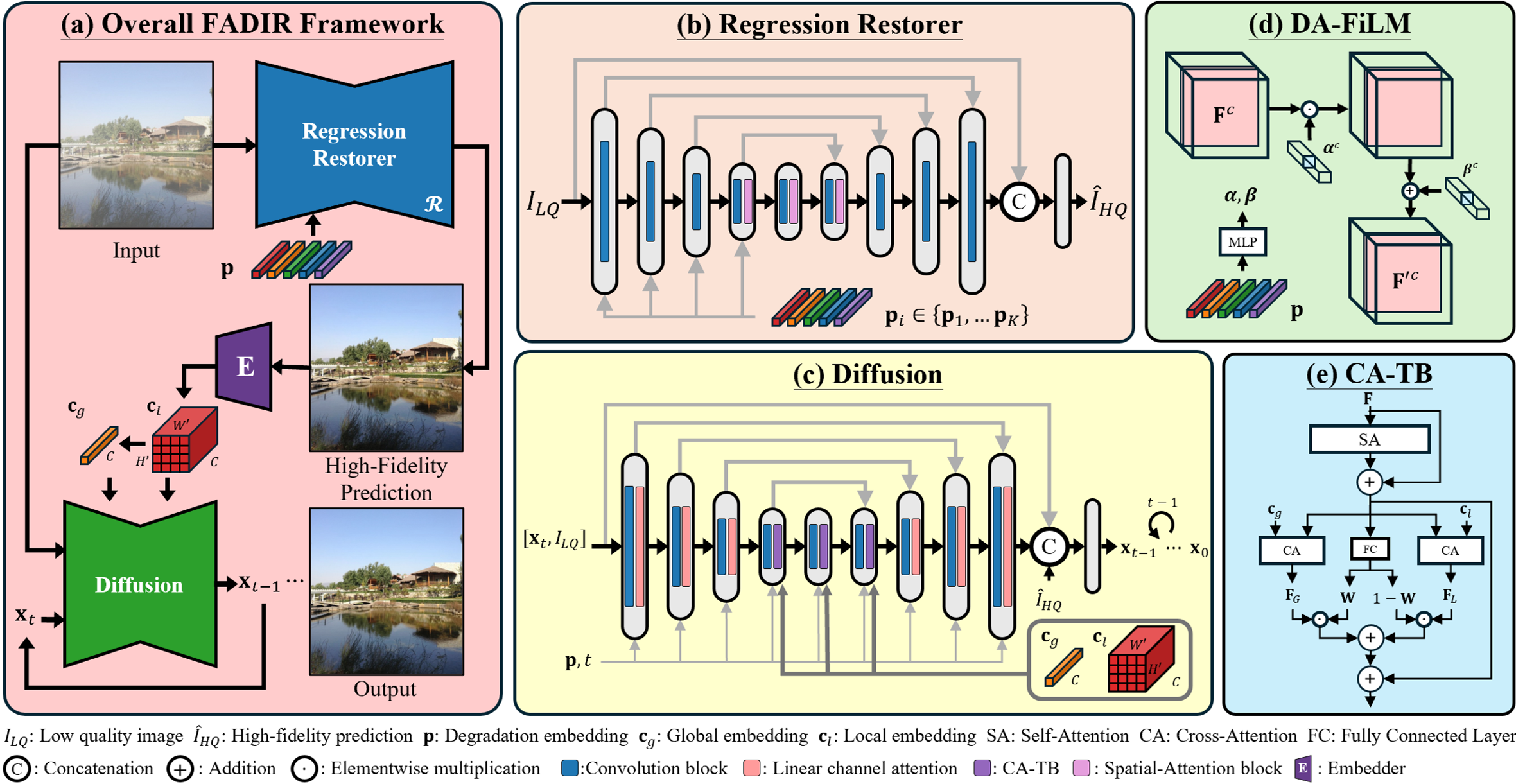}
    \caption{
    \textbf{Overview of the FADIR framework.} 
    (a) The overall FADIR two-stage framework.
    (b) The regression restorer, with FiLM-based degradation-aware conditioning for efficient degradation encoding.
    (c) The diffusion backbone, guided by dual-granularity, high-fidelity signals from the restorer.
    (d) The degradation-aware feature-wise linear modulation (DA-FiLM) block.
    (e) The context-aware transformer block (CA-TB), which effectively incorporates guidance from the first-stage restorer.
    }
    \label{fig:architecture}
\end{figure*}

%--- Remark 1 ---
\begin{remark}[Dual-Granularity Context]
\label{rem:dual_granularity}
Degradation types that primarily alter spatially invariant image statistics, such as global contrast reduction in haze or brightness attenuation in low-light conditions, are most efficiently characterized by a compact global descriptor.
Spatially localized degradations, such as pixel-level noise or rain streaks, instead require spatial embeddings to preserve region-specific context.
The two granularities cover different degradation profiles and supply complementary information.
\end{remark}

%--- Corollary 3 ---
\begin{corollary}[Fidelity Gain from Trajectory Anchoring]
\label{cor:anchor_gain}
Let $\hat{\mathbf{x}}_R = \mathcal{R}(I_{\mathrm{LQ}})$ be the regression prediction, fixed
at sampling time and independent of $\{\bm{\epsilon}_t\}$, with error
$\bm{e}_R = \hat{\mathbf{x}}_R - \mathbf{x}_0$, and let the anchored estimate at step $t$ be
$\hat{\mathbf{x}}_t^{\rho} = (1-\rho)\hat{\mathbf{x}}_t + \rho\hat{\mathbf{x}}_R$ with
anchoring strength $\rho \in [0,1]$. Then
$\mathbb{E}[\lVert\bm{e}_t^{\rho}\rVert^2]$ with
$\bm{e}_t^{\rho} = (1-\rho)\bm{e}_t + \rho\bm{e}_R$ is convex in $\rho$ and minimized at
$\rho_t^{\star} = (\mathbb{E}[\lVert\bm{e}_t\rVert^2]
- \langle\bm{e}_t,\bm{e}_R\rangle) / \mathbb{E}[\lVert\bm{e}_t-\bm{e}_R\rVert^2]$, where
$\langle\bm{e}_t,\bm{e}_R\rangle = \mathbb{E}[\bm{e}_t^{\top}\bm{e}_R]$. Whenever
$\rho_t^{\star} > 0$, we have $\mathbb{E}[\lVert\bm{e}_t^{\rho}\rVert^2]
\le \mathbb{E}[\lVert\bm{e}_t\rVert^2]$ for all $\rho \in [0,\min(2\rho_t^{\star},1)]$. Anchoring is unprofitable otherwise. Every term of $\mathcal{E}_{\mathrm{est}}$ in
\cref{eq:error_decomp}, including $\bm{e}^{\star}_1$, therefore does not increase.
\end{corollary}
% \begin{corollary}[Fidelity Gain from Trajectory Anchoring]
% \label{cor:anchor_gain}
% Let $\hat{\mathbf{x}}_R = \mathcal{R}(I_{\mathrm{LQ}})$ be the regression prediction with fixed error $\boldsymbol{e}_R = \hat{\mathbf{x}}_R - \mathbf{x}_0$, and let the anchored clean-image estimate at step $t$ be $\hat{\mathbf{x}}_t^{\rho} = (1-\rho)\,\hat{\mathbf{x}}_t + \rho\,\hat{\mathbf{x}}_R$ with anchoring strength $\rho \in [0,1]$. The per-step estimation error $\boldsymbol{e}_t^{\rho} = (1-\rho)\,\boldsymbol{e}_t + \rho\,\boldsymbol{e}_R$ then has an expected squared norm that is convex in $\rho$ and minimized at
% $\rho_t^{\star}
% = (\mathbb{E}[\lVert\boldsymbol{e}_t\rVert^2] - \langle\boldsymbol{e}_t,\boldsymbol{e}_R\rangle)
% / \mathbb{E}[\lVert\boldsymbol{e}_t - \boldsymbol{e}_R\rVert^2]$,
% where $\langle\boldsymbol{e}_t,\boldsymbol{e}_R\rangle = \mathbb{E}[\boldsymbol{e}_t^{\top}\boldsymbol{e}_R]$, with $\mathbb{E}[\lVert\boldsymbol{e}_t^{\rho}\rVert^2]
% \leq \mathbb{E}[\lVert\boldsymbol{e}_t\rVert^2]$ for all
% $\rho \in [0,\,2\rho_t^{\star}]$. Substituting this reduced per-step error into \cref{eq:error_decomp} lowers the overall estimation bound, $\mathcal{E}_{\mathrm{est}}^{\rho} \leq \mathcal{E}_{\mathrm{est}}$.
% \end{corollary}

Proofs of \cref{prop:error_decomp} and all corollaries are provided in Appendix~A.

%--- Remark 2 ---
\begin{remark}[Optimal Anchoring and Task Dependence]
\label{rem:anchor_taskdep}
When $\langle\boldsymbol{e}_t,\boldsymbol{e}_R\rangle < \min(\mathbb{E}[\lVert\boldsymbol{e}_t\rVert^2], \mathbb{E}[\lVert\boldsymbol{e}_R\rVert^2])$, the optimum $\rho_t^\star$ lies strictly inside $(0,1)$, and the anchored error therefore falls \emph{below both} the diffusion estimate and the regression prediction. When the two errors are uncorrelated ($\langle\boldsymbol{e}_t,\boldsymbol{e}_R\rangle \approx 0$), this optimum reduces to the inverse-variance weight $\rho_t^\star = \mathbb{E}[\lVert\boldsymbol{e}_t\rVert^2] / (\mathbb{E}[\lVert\boldsymbol{e}_t\rVert^2] + \mathbb{E}[\lVert\boldsymbol{e}_R\rVert^2])$. 
Anchoring is thus stronger when the diffusion estimate is less reliable (as in denoising) and weaker when diffusion already surpasses the anchor (as in low-light). A single global $\rho$ therefore trades per-task optimality for simplicity.
% Moreover, the per-step bound is itself conservative, since anchoring at every reverse step also curbs the error that would otherwise accumulate through the propagation factor $A_t$.
\end{remark}
\Cref{cor:context_gain,cor:anchor_gain} hold step by step, since conditioning and anchoring also alter the states that the reverse process visits. They therefore tighten the per-step terms of $\mathcal{E}_{\mathrm{est}}$ rather than guaranteeing a lower end-to-end error.

\subsection{Framework Overview}
\label{sec:framework_overview}
FADIR addresses the two error components in \cref{prop:error_decomp} via a two-stage pipeline (\cref{fig:architecture}~(a)). The first stage produces a fidelity reference. A lightweight regression restorer $\mathcal{R}$ maps the degraded input $I_{\mathrm{LQ}}$ to a high-fidelity estimate $\hat{I}_{\mathrm{HQ}}$, from which a context embedder derives two representations: a global vector $\mathbf{c}_{\mathrm{g}}$ for scene-level statistics and a local map $\mathbf{c}_{\mathrm{l}}$ for spatial structure (\cref{rem:dual_granularity}). The second stage uses that reference as an informative condition without being bounded by it. A diffusion model driven by the degraded input $\mathbf{y}$ conditions its score network on $\mathbf{c}_{\mathrm{g}}$ and $\mathbf{c}_{\mathrm{l}}$, and anchors each per-step estimate toward $\hat{I}_{\mathrm{HQ}}$. Both routes tighten the per-step terms of $\mathcal{E}_{\mathrm{est}}$ (\cref{cor:context_gain,cor:anchor_gain}). At inference, controllable sampling adjusts the noise scale $\gamma$ to traverse the distortion--perception tradeoff without retraining (\cref{cor:gamma_scaling}).

\subsection{Lightweight Regression Restorer}
\label{sec:regression_restorer}
To tighten the estimation-error bound $\mathcal{E}_{\mathrm{est}}$ in \cref{prop:error_decomp}, the first stage regression restorer (\cref{fig:architecture}~(b)) predicts a high-quality image that serves as the conditioning signal for diffusion. The restorer $\mathcal{R}$ adopts a lightweight U-Net~\cite{ronneberger2015u} with transformer blocks only at the lowest-resolution stage for global modeling. 
We further examine the parameter count of $\mathcal{R}$ relative to regression-based methods in Appendix~C.
To handle heterogeneous degradations in one model, we follow the prompt-based AiOIR paradigm~\cite{DBLP:journals/corr/abs-2306-13090, li2023prompt, ma2023prores}: a learnable per-degradation prompt modulates \emph{encoder} features via degradation-aware feature-wise linear modulation (DA-FiLM), illustrated in \cref{fig:architecture}~(d). Conditioning is confined to the encoder, which absorbs the distributional shift across degradations, while the bottleneck and decoder stay degradation-agnostic. $\mathcal{R}$ is trained with a pixel-wise $\ell_1$ loss $\mathcal{L}_{\mathrm{reg}} = \lVert \hat{I}_{\mathrm{HQ}} - I_{\mathrm{HQ}} \rVert_1$.
% By \cref{cor:context_gain}, context derived from an accurate $\hat{I}_{\mathrm{HQ}}$ reduces the per-step estimation error by the amount it shifts the estimate, so first-stage accuracy translates directly into more informative context. \cref{tab:ablation_embedding} reports the corresponding ablation. 

% --- §3.5 Context-Aware Conditioning
\subsection{Context-Aware Conditioning}
\label{sec:context_conditioning}
\Cref{cor:context_gain} quantifies the fidelity gain from
conditioning the score network on context, measured by how far the context shifts the estimate formed from $(\tilde{\mathbf{x}}_t,\mathbf{y},t)$ alone.
Given the first-stage prediction $\hat{I}_{\mathrm{HQ}} \in \mathbb{R}^{H \times W \times 3}$, a lightweight embedder of residual blocks~\cite{he2016deep} and downsampling layers produces a local context map $\mathbf{c}_{\mathrm{l}} \in \mathbb{R}^{H' \times W' \times C}$ ($H'=H/8$, $W'=W/8$), which preserves region-wise structural cues analogous to classical local descriptors~\cite{lowe2004distinctive}. Global average pooling then reduces it to a global context vector $\mathbf{c}_{\mathrm{g}} \in \mathbb{R}^{C}$ that encodes spatially invariant scene-level statistics in the spirit of holistic image representations~\cite{arandjelovic2016netvlad}. As \cref{rem:dual_granularity} notes, scene-level statistics dominate haze and low-light, while rain, noise, and blur are spatially localized. The two representations therefore contribute complementary information, and \cref{tab:ablation_embedding} reports the corresponding ablation. We write $c=(\mathbf{c}_{\mathrm{g}},\mathbf{c}_{\mathrm{l}})$ for the combined context.

These embeddings are integrated into the diffusion backbone (\cref{fig:architecture}~(c)) via a context-aware transformer block (CA-TB), shown in \cref{fig:architecture}~(e). Given a U-Net feature map $\mathbf{F} \in \mathbb{R}^{H' \times W' \times C}$, the block flattens it into a sequence of length $H'W'$, then applies layer normalization~\cite{ba2016layer} and self-attention~\cite{vaswani2017attention}:
\begin{equation}
\label{eq:self_attn}
\mathbf{F}_{\mathrm{self}}
= \mathrm{SA}\!\bigl(\mathrm{LN}(\mathrm{flatten}(\mathbf{F}))\bigr)+\mathbf{F}.
\end{equation}
Cross-attention is then performed separately with each context representation, treating $\mathbf{c}_{\mathrm{g}}$ as a single token of shape $1 \times C$ and flattening $\mathbf{c}_{\mathrm{l}}$ to $(H'W') \times C$:
\begin{equation}
\label{eq:cross_attn}
\resizebox{0.45\columnwidth}{!}{$
\begin{aligned}
\mathbf{F}_{\mathrm{G}} &= \mathrm{CA}\!\bigl(\mathrm{LN}(\mathbf{F}_{\mathrm{self}}),\; \mathbf{c}_{\mathrm{g}}\bigr), \\
\mathbf{F}_{\mathrm{L}} &= \mathrm{CA}\!\bigl(\mathrm{LN}(\mathbf{F}_{\mathrm{self}}),\; \mathbf{c}_{\mathrm{l}}\bigr).
\end{aligned}
$}
\end{equation}
To adaptively balance global and local cues, a spatial-channel weighting map is computed from $\mathbf{F}_{\mathrm{self}}$ by a fully-connected layer, as
$\mathbf{W} = \sigma (\mathrm{reshape} \bigl(
  \mathrm{FC}(\mathbf{F}_{\mathrm{self}}),\;
  H'\!\times\! W'\!\times\! C\bigr) )$.
The final output is obtained by combining both cross-attended streams with a residual connection:
\begin{equation}
\label{eq:adaptive_fusion}
\mathbf{F}_{\mathrm{out}}
= \mathbf{W} \odot \mathbf{F}_{\mathrm{G}}
+ (1 - \mathbf{W}) \odot \mathbf{F}_{\mathrm{L}}
+ \mathbf{F}_{\mathrm{self}}\,,
\end{equation}
where $\odot$ denotes element-wise multiplication.

\subsection{Trajectory Anchoring}
\label{sec:trajectory_anchoring}
Whereas context $c$ enriches the score network's input, \cref{cor:anchor_gain} corrects its \emph{output}: at every reverse step, we shrink the clean-image estimate $\hat{\mathbf{x}}_t$ toward the regression prediction $\hat{\mathbf{x}}_R$ with an anchoring strength $\rho \in [0,1]$, 
\begin{equation} 
\label{eq:anchor_update} \hat{\mathbf{x}}_t^{\rho} = (1-\rho)\,\hat{\mathbf{x}}_t + \rho\,\hat{\mathbf{x}}_R, 
\end{equation} 
and use $\hat{\mathbf{x}}_t^{\rho}$ in place of $\hat{\mathbf{x}}_t$ when forming the posterior mean in \cref{eq:state_from_posterior_sampling}. Since $\hat{\mathbf{x}}_R$ is computed once by the frozen restorer and reused at every step, this adds negligible cost and requires no retraining. 
By \cref{cor:anchor_gain}, any $\rho \in [0,\min(1,2\rho_t^{\star})]$ does not increase the per-step estimation error. We therefore apply a fixed $\rho=0.2$ in the deterministic fidelity mode ($\gamma=0$) and only a small $\rho=0.05$ in the stochastic perception mode ($\gamma=1$), where stronger shrinkage toward the smooth regression prediction would erode the high-frequency detail that stochastic sampling recovers. \Cref{rem:anchor_taskdep} places the anchored error below both the diffusion estimate and the regression prediction, which is what keeps the reverse trajectory from being capped at the fidelity of $\hat{\mathbf{x}}_R$.

\subsection{Controllable Sampling}
\label{sec:controllable_sampling}
Both preceding mechanisms target $\mathcal{E}_{\mathrm{est}}$. \Cref{cor:gamma_scaling} establishes that the remaining term, $\mathcal{E}_{\mathrm{sto}}$, scales quadratically with the noise scale~$\gamma$. A single scalar therefore determines the fidelity lost during reverse diffusion.
In standard posterior sampling, each reverse step draws $\tilde{\mathbf{x}}_{t-1} \sim \mathcal{N}(\tilde{\bm{\mu}}_t,\, \tilde{\beta}_t\,\mathbf{I})$. These perturbations promote perceptual diversity while introducing pixel-level deviations from the optimal mean trajectory. To enable fine-grained control over this tradeoff, the reverse update is generalized as
\begin{equation}
\label{eq:reverse_update_gamma}
\tilde{\mathbf{x}}_{t-1}
= \tilde{\bm{\mu}}_t
+ \gamma\sqrt{\tilde{\beta}_t}\,\bm{\epsilon}_t\,,
\quad
\bm{\epsilon}_t \sim \mathcal{N}(\mathbf{0},\, \mathbf{I})\,,
\end{equation}
where $\gamma \in [0,1]$ continuously interpolates between fully deterministic sampling ($\gamma=0$), which eliminates $\mathcal{E}_{\mathrm{sto}}$ entirely by following the mean trajectory, and standard stochastic sampling ($\gamma=1$), which preserves the full posterior variance for maximal perceptual richness. 
This mechanism requires no retraining and provides a continuous operating curve from high-fidelity to high-perception restoration.

\begin{table*}[t]
\centering
\small
\renewcommand{\arraystretch}{1.15}
\setlength{\tabcolsep}{1.5pt}
\begin{tabular}{l *{18}{c}}
\toprule
\multirow{3}{*}{\textbf{Method}}
  & \multicolumn{3}{c}{\textbf{Dehazing}}
  & \multicolumn{3}{c}{\textbf{Deraining}}
  & \multicolumn{3}{c}{\textbf{Denoising}}
  & \multicolumn{3}{c}{\textbf{Deblurring}}
  & \multicolumn{3}{c}{\textbf{Low-light}}
  & \multicolumn{3}{c}{\textbf{Average}} \\
\cmidrule(lr){2-4}\cmidrule(lr){5-7}\cmidrule(lr){8-10}\cmidrule(lr){11-13}\cmidrule(lr){14-16}\cmidrule(lr){17-19}
  & \multicolumn{3}{c}{SOTS}
  & \multicolumn{3}{c}{Rain100L}
  & \multicolumn{3}{c}{CBSD68 ($\sigma=25$)}
  & \multicolumn{3}{c}{GoPro}
  & \multicolumn{3}{c}{LOL-v1}
  & \multicolumn{3}{c}{} \\
  & PSNR & SSIM & LPIPS
  & PSNR & SSIM & LPIPS
  & PSNR & SSIM & LPIPS
  & PSNR & SSIM & LPIPS
  & PSNR & SSIM & LPIPS
  & PSNR & SSIM & LPIPS \\
\midrule
\multicolumn{19}{l}{\textit{Regression-based Methods}} \\
\midrule
PromptIR
  & 30.41 & 0.972 & 0.017
  & 36.17 & 0.970 & 0.024
  & 31.20 & 0.885 & 0.097
  & 27.93 & 0.851 & 0.155
  & 22.89 & 0.829 & 0.098
  & 29.72 & 0.901 & 0.078 \\
DA-RCOT
  & 30.96 & 0.975 & \textbf{0.008}
  & \underline{37.87} & \underline{0.980} & \underline{0.012}
  & 31.23 & 0.888 & \textbf{0.082}
  & 28.68 & 0.872 & 0.135
  & 23.25 & 0.836 & \textbf{0.084}
  & 30.40 & 0.910 & \underline{0.064} \\
DFPIR
  & 31.64 & 0.979 & $-$
  & 37.62 & 0.978 & $-$
  & 31.29 & 0.889 & $-$
  & 28.82 & 0.873 & $-$
  & \textbf{23.82} & 0.843 & $-$
  & 30.64 & 0.912 & $-$ \\
AnyIR
  & 31.77 & \textbf{0.982} & 0.012
  & \textbf{39.00} & \textbf{0.983} & \textbf{0.011}
  & \underline{31.44} & \textbf{0.892} & 0.113
  & 28.52 & 0.867 & 0.177
  & 23.03 & \underline{0.857} & 0.114
  & \underline{30.75} & \underline{0.916} & 0.085 \\
\midrule
\multicolumn{19}{l}{\textit{Diffusion-based Methods}} \\
\midrule
IR-SDE
  & 24.56 & 0.940 & 0.047
  & 34.12 & 0.951 & 0.040
  & 30.89 & 0.865 & 0.089
  & 26.34 & 0.800 & 0.162
  & 20.07 & 0.780 & 0.102
  & 27.20 & 0.867 & 0.088 \\
DA-CLIP
  & 29.78 & 0.968 & 0.014
  & 35.65 & 0.962 & 0.022
  & 30.93 & 0.885 & 0.089
  & 27.31 & 0.838 & 0.143
  & 21.66 & 0.828 & 0.095
  & 29.07 & 0.896 & 0.073 \\
DiffRes
  & 27.23 & 0.958 & $-$
  & 37.25 & 0.979 & $-$
  & \textbf{32.07} & \underline{0.890} & $-$
  & 29.33 & 0.883 & $-$
  & 23.13 & 0.843 & $-$
  & 29.80 & 0.911 & $-$ \\
\rowcolor{gray!12}
\textbf{Ours (S.S.)}
  & \underline{32.09} & 0.978 & \underline{0.011}
  & 36.74 & 0.976 & 0.015
  & 29.85 & 0.852 & \underline{0.084}
  & \underline{29.85} & \underline{0.891} & \textbf{0.095}
  & \underline{23.59} & 0.855 & \underline{0.091}
  & 30.42 & 0.910 & \best{0.059} \\
\rowcolor{gray!12}
\textbf{Ours (D.S.)}
  & \textbf{32.35} & \underline{0.981} & \underline{0.011}
  & 37.44 & \underline{0.980} & 0.014
  & \underline{31.44} & 0.884 & 0.133
  & \textbf{30.82} & \textbf{0.911} & \underline{0.131}
  & 23.54 & \textbf{0.866} & 0.113
  & \best{31.12} & \best{0.924} & 0.080 \\
\bottomrule
\end{tabular}
\caption{\textbf{Quantitative comparison with state-of-the-art methods.}
Results on five restoration tasks are reported as PSNR$\uparrow$\,/\,SSIM$\uparrow$\,/\,LPIPS$\downarrow$.
$-$ indicates the metric was not reported by the original authors.}
\label{tab:main_5task}
\end{table*}

% --- §3.7 Training Objectives (entirely new) ---
\subsection{Training Objectives}
\label{sec:training_objectives}
The proposed framework is trained in two sequential stages. In the first stage, the regression restorer $\mathcal{R}$ is optimized with the pixel-wise $\ell_1$ loss $\mathcal{L}_{\mathrm{reg}}$. After convergence, its weights are frozen, so the context embeddings are computed from a reference that does not drift during second-stage training. In the second stage, the diffusion model, the context embedder, and the context-aware transformer blocks are jointly optimized under the IR-SDE maximum likelihood objective. Specifically, given a forward-process sample $\mathbf{x}_t$ at timestep~$t$, the noise prediction network $\tilde{\epsilon}_\phi(\mathbf{x}_t, \mathbf{y}, c, t)$ is trained to approximate the optimal reverse state
\begin{equation}
\label{eq:loss_diff}
\mathcal{L}_{\mathrm{diff}}
= \sum_{t=1}^{T} w_t\;
  \mathbb{E}\!\left[
    \left\lVert
      \mathbf{x}_{t}-(d\mathbf{x}_t)_{\tilde{\epsilon}_\phi}
      - \mathbf{x}_{t-1}^\star
    \right\rVert^2
  \right],
\end{equation}
where $(d\mathbf{x}_t)_{\tilde{\epsilon}_\phi}$ denotes the reverse-step approximation from \cref{eq:reverse_sde}, $\mathbf{x}_{t-1}^\star$ is the optimal reverse state obtained by evaluating the posterior mean $\tilde{\bm{\mu}}_t$ from \cref{eq:posterior_sampling_mean_var} with the ground-truth $\mathbf{x}_0$, and $w_t$ is a time-dependent weight.

\section{Experimental Results}
\subsection{Experimental Setups}
\noindent\textbf{Datasets.}\hspace{1em}
For denoising, we train on BSD400~\cite{arbelaez2010contour} and WED~\cite{ma2016waterloo} and evaluate on CBSD68~\cite{martin2001database} with Gaussian noise at $\sigma \in \{15, 25, 50\}$. Deraining follows the Rain100~(L\&H) split~\cite{yang2019joint}. Dehazing uses RESIDE~\cite{li2018benchmarking}, with OTS for training and SOTS for testing. Deblurring follows the GoPro split~\cite{nah2017deep}, and low-light enhancement follows the LOL-v1 split~\cite{wei2018deep}.
% For denoising, the BSD400~\cite{arbelaez2010contour} and WED~\cite{ma2016waterloo} datasets are used for training, with evaluation conducted on CBSD68~\cite{martin2001database} under additive Gaussian noise at $\sigma \in \{15, 25, 50\}$. Deraining follows the Rain100~(L\&H) split~\cite{yang2019joint}. Dehazing uses the outdoor training subset (OTS) of RESIDE~\cite{li2018benchmarking}, evaluated on the standard outdoor test set (SOTS). Deblurring follows the official GoPro split~\cite{nah2017deep}. Low-light enhancement uses the LOL-v1 dataset~\cite{wei2018deep} with its standard training and testing split.

\noindent\textbf{Evaluation Metrics.}\hspace{1em}
Pixel-wise fidelity is measured by PSNR~\cite{gonzalez2009digital} and SSIM~\cite{wang2004image}, and perceptual quality by LPIPS~\cite{zhang2018unreasonable}. We report FADIR under two inference settings, deterministic sampling ($\gamma=0$, \textbf{D.S.}) and stochastic sampling ($\gamma=1$, \textbf{S.S.}), each using the anchoring strength specified in \cref{sec:trajectory_anchoring}.
The tradeoff is traversed by $\gamma$, while $\rho$ acts as a fixed fidelity correction set per mode; \cref{tab:diffusion_noise_scale,tab:anchor_correction} vary the two separately.
Throughout all tables, the best and second-best results are highlighted in \textbf{bold} and \underline{underline}, respectively, and the best average result for each metric is additionally marked in \textcolor{red}{\textbf{red}}.

\noindent\textbf{Baselines.}\hspace{1em}
We compare against regression-based PromptIR~\cite{DBLP:journals/corr/abs-2306-13090}, DA-RCOT~\cite{tang2025degradation}, DFPIR~\cite{tian2025degradation}, and AnyIR~\cite{DBLP:journals/tmlr/RenZWLLPTYGS26}, and diffusion-based IR-SDE~\cite{luo2023image}, DA-CLIP~\cite{luo2023controlling}, and DiffRes~\cite{wang2025adapting}, all SDE-based and thus directly comparable to FADIR. DiffBIR~\cite{lin2024diffbir} is excluded, as it targets blind super-resolution, blind image denoising, and blind face restoration, which differ substantially from the degradation settings of our five-task benchmark.
Comparisons with DiffUIR~\cite{DBLP:conf/cvpr/ZhengWYZH024}, FoundIR~\cite{DBLP:conf/iccv/LiCDTP25}, and FAPE-IR~\cite{DBLP:conf/cvpr/LiuXYWCJ26}, together with an extended discussion of related work, are provided in Appendix~C.4 and Appendix~E.

\subsection{Quantitative Comparison}
\noindent\textbf{Five-task benchmark.}\hspace{1em}
\Cref{tab:main_5task} reveals a structural gap in prior methods, as no single model simultaneously achieves the best pixel-level fidelity and perceptual quality. 
Among the baselines, the regression model AnyIR attains the highest average PSNR (30.75~dB) while trailing in LPIPS. FADIR bridges this gap within a single model, and the two operating points primarily differ in the sampling noise scale.
Under stochastic sampling, FADIR achieves the best average LPIPS (0.059). This result improves on the previous best, DA-RCOT (0.064), and on all diffusion-based baselines (e.g., DA-CLIP, 0.073), while maintaining an average PSNR that is 0.62~dB higher than the strongest diffusion baseline, DiffRes. Under deterministic sampling, FADIR reaches the highest average PSNR (31.12~dB) and SSIM (0.924), exceeding DiffRes by 1.32~dB and the strongest regression baseline, AnyIR, by 0.37~dB in PSNR.
Taken together, a single trained FADIR model reaches the best average result on each of the three metrics, with the noise scale changed between them.

\begin{table}[t]
\centering
\small
\setlength{\tabcolsep}{1.2mm}
\begin{tabular}{l cc cc cc}
\toprule
\multirow{2}{*}{\textbf{Method}}
 & \multicolumn{2}{c}{\textbf{Derain}}
 & \multicolumn{2}{c}{$\mathbf{\sigma=60}$}
 & \multicolumn{2}{c}{$\mathbf{\sigma=75}$} \\
\cmidrule(lr){2-3}\cmidrule(lr){4-5}\cmidrule(lr){6-7}
 & PSNR & SSIM & PSNR & SSIM & PSNR & SSIM \\
\midrule
IR-SDE   & 29.53 & 0.912 & 17.84 & 0.413 & 15.10 & 0.337 \\
PromptIR & 31.65 & 0.929 & 23.78 & 0.616 & 19.23 & 0.502 \\
DA-CLIP  & 33.61 & 0.950 & 20.18 & 0.495 & 16.78 & 0.384 \\
DA-RCOT  & \underline{34.23} & \underline{0.962} & \underline{25.89} & \underline{0.685} & \underline{21.64} & \underline{0.571} \\
\midrule
Ours & \textbf{34.93} & \textbf{0.964} & \textbf{26.12} & \textbf{0.709} & \textbf{24.09} & \textbf{0.633} \\
\bottomrule
\end{tabular}
\caption{\textbf{Unseen degradation levels.}
Deraining: trained on Rain100H, tested on Rain100L.
Denoising: trained on $\sigma\in\{15,25,50\}$, tested on unseen $\sigma=60,75$.}
\label{tab:ood}
\end{table}

\begin{table}[t]
\centering
\small
\setlength{\tabcolsep}{1.2mm}
\begin{tabular}{lccc}
\toprule
\textbf{Variant} & \textbf{PSNR} $\uparrow$ & \textbf{SSIM} $\uparrow$ & \textbf{LPIPS} $\downarrow$ \\
\midrule
w/o Context Embs. & 30.11 & 0.910 & 0.096 \\
w/ Global Emb.    & 30.99 & 0.919 & 0.095 \\
w/ Local Emb.     & \textbf{31.02} & 0.919 & 0.094 \\
w/ Context Embs.  & 31.01 & \textbf{0.920} & \textbf{0.091} \\
\bottomrule
\end{tabular}
\caption{\textbf{Ablation on dual-granularity context embeddings.} We compare FADIR with no context, global-only, local-only, and both embeddings.}
\label{tab:ablation_embedding}
\end{table}

\begin{figure}[t]
    \centering
    \includegraphics[width=1.0\linewidth]{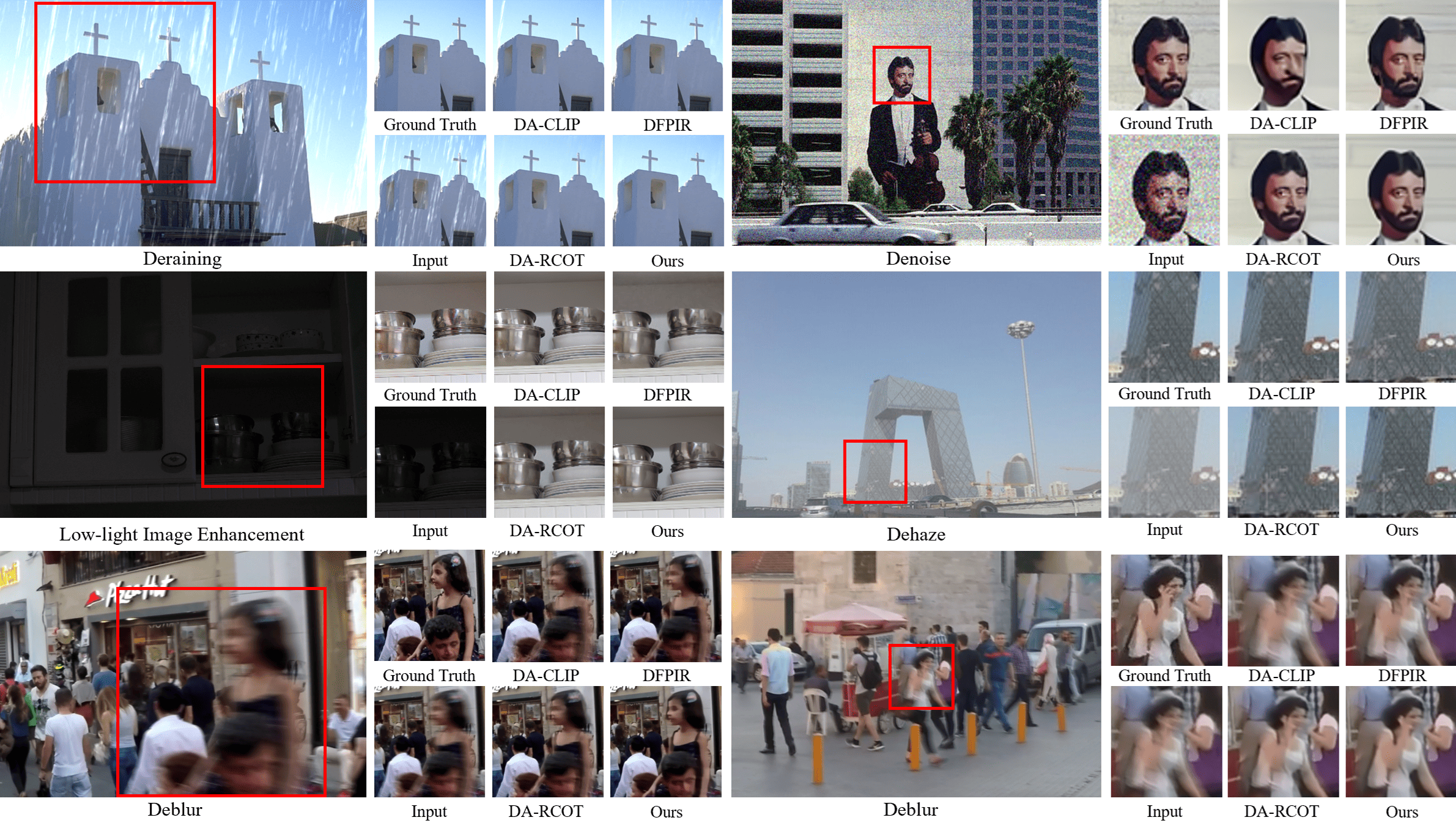}
    \caption{\textbf{Qualitative results.} Visual comparisons between ours (D.S.) and representative regression- and diffusion-based methods. Additional results are provided in Appendix~C. \textbf{(Zoom in for better view.)}}
    \label{fig:qualitative_result}
\end{figure}

\noindent\textbf{Generalization to unseen degradation levels.}\hspace{1em}
\Cref{tab:ood} evaluates robustness beyond the training distribution. 
For deraining, all methods are trained on heavy rain (Rain100H) and tested on light rain (Rain100L). For denoising, training uses $\sigma \in \{15, 25, 50\}$, while evaluation uses unseen levels $\sigma = 60$ and $75$. Our method achieves the highest PSNR and SSIM across all settings. Compared with the strongest baseline, DA-RCOT, it improves PSNR by +0.70~dB on deraining and by +0.23~dB and +2.45~dB at $\sigma=60$ and $75$, respectively. These results demonstrate strong generalization to unseen degradation levels beyond the training distribution.

\noindent\textbf{Efficiency.}\hspace{1em}
At the default 100 steps, FADIR costs about as much as other SDE-based restorers, with FLOPs between those of DA-CLIP and IR-SDE. In the deterministic setting, this cost can be reduced substantially: since the regression prediction already approximates the clean image, the reverse process can start from this prediction perturbed with noise at an intermediate timestep. Deterministic sampling then needs only 5 NFE and runs in 0.149~s, about $13\times$ faster than the default setting, while retaining 31.07~dB PSNR (Appendix~C.5).

\subsection{Qualitative Analysis}
\label{sec:qualitative_results}
\begin{figure}[t]
    \centering
    \includegraphics[width=1.0\linewidth]{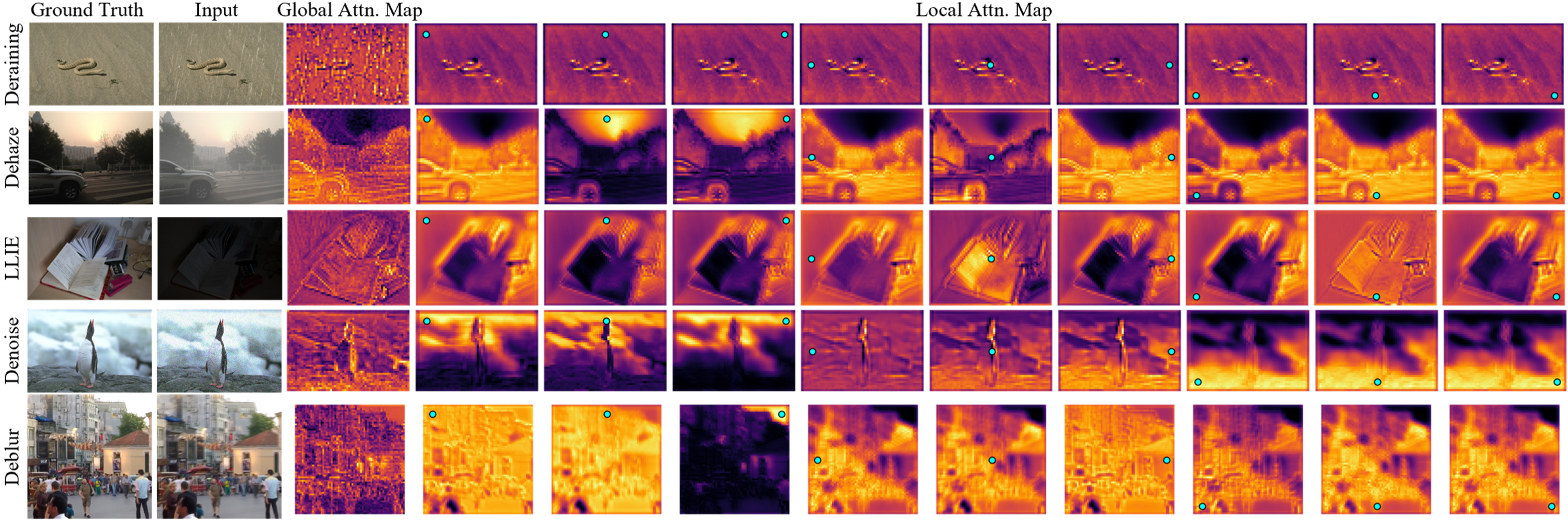}
    \caption{\textbf{Visualization of CA-TB.} 
    The global map shows the similarity between $\mathbf{c}_\mathrm{g}$ and each spatial query; the local map shows the attention of the query pixel (green dot) over $\mathbf{c}_\mathrm{l}$. The global map spreads across the scene, whereas the local map concentrates near the query pixel.
    }
    \label{fig:attn_map}
\end{figure}

% [Yu-Syuan's 2026-07-27 version: the stochastic-variant clause was removed here.]
% Fig.~\ref{fig:qualitative_result} presents a qualitative comparison against state-of-the-art methods. For structure-heavy scenes such as motion blur and rain streaks, the deterministic variant preserves edge sharpness better than the over-smoothed regression outputs and shows sharper structure than prior diffusion baselines
% Beyond output quality, Fig.~\ref{fig:attn_map} illustrates how the dual-granularity context operates. The global context vector produces broadly distributed attention for holistic guidance, whereas the local context map yields query-dependent attention focused on location-specific cues, reflecting their complementary roles.
\Cref{fig:qualitative_result} compares FADIR under deterministic sampling against representative methods from both families. Two patterns recur across the panels. Rain streaks and motion blur destroy structure rather than texture, and the two families fail differently on them. Regression baselines return smooth surfaces on which the underlying edges are unrecoverable, while DA-CLIP sharpens edges at the cost of local structure. FADIR retains both, and the denoising case separates the two effects most clearly: the competing methods flatten the face into a nearly uniform region, whereas the context-conditioned trajectory preserves its contours. This behavior follows from the conditioning signal rather than from the sampling noise, and \cref{fig:attn_map} depicts how the two context granularities differ in reach. The global context vector produces broadly distributed attention that carries scene-level guidance, whereas the local context map yields query-dependent attention concentrated on location-specific cues, which is the visual counterpart of the complementary behavior measured in \cref{tab:ablation_embedding}. Appendix~C visualizes the perceptual end of the sampling range, where $\gamma$ rather than conditioning governs the output.

\begin{table}[t]
\centering
\small
\setlength{\tabcolsep}{1.5mm}
\begin{tabular}{lccc}
\toprule
$\mathbf{\gamma}$ & \textbf{PSNR} $\uparrow$ & \textbf{SSIM} $\uparrow$ & \textbf{LPIPS} $\downarrow$ \\
\midrule
0.0 & \textbf{30.77} & \textbf{0.905} & 0.100 \\
0.4 & 30.64 & 0.904 & 0.096 \\
0.6 & 30.48 & 0.903 & 0.090 \\
1.0 & 29.62 & 0.884 & \textbf{0.064} \\
\bottomrule
\end{tabular}
\caption{\textbf{Ablation on noise scale $\gamma$.} Averaged over the denoising, deraining, and low-light tasks, with $\rho=0$ to isolate the effect of $\gamma$. Larger $\gamma$ trades fidelity for perceptual quality.}
\label{tab:diffusion_noise_scale}
\end{table}

\subsection{Ablation Study}
Each ablation below targets one mechanism from \cref{sec:theoretical_analysis} and reports the error term that mechanism is meant to control.

\noindent\textbf{Dual-granularity context embeddings.}\hspace{1em}
% \Cref{tab:ablation_embedding} evaluates four configurations for context conditioning of diffusion model. Removing context embeddings degrades average PSNR by 0.90~dB and increases LPIPS, supporting \cref{cor:context_gain} that regression-derived context provides information about the ground truth $\mathbf{x}_0$, thereby reducing the per-step estimation error $\mathcal{E}_{\mathrm{est}}$ throughout the reverse diffusion process. Using either global or local embeddings substantially improves performance, with local embeddings achieving slightly higher PSNR. Combining both embeddings yields the best SSIM and LPIPS while maintaining comparable PSNR, indicating that global semantic context and local structural cues provide complementary information, consistent with the dual-granularity design in \cref{rem:dual_granularity}.
The four configurations in \cref{tab:ablation_embedding} separate the contribution of each granularity to the estimation term. Removing context altogether costs 0.90~dB of average PSNR and raises LPIPS. \Cref{cor:context_gain} anticipates this outcome: context derived from the regression prediction carries information about the ground truth $\mathbf{x}_0$ and reduces the per-step estimation error $\mathcal{E}_{\mathrm{est}}$ along the reverse trajectory. Either granularity alone recovers nearly all of that PSNR gap, and the two differ instead on the remaining metrics. Combining them produces the best SSIM and LPIPS at comparable PSNR, which places the global and local embeddings in a complementary relation rather than a hierarchical one, in line with \cref{rem:dual_granularity}.

\noindent\textbf{Controllable noise scale $\gamma$.}\hspace{1em}
\Cref{tab:diffusion_noise_scale} sweeps $\gamma$ over $[0,1]$ and traces the resulting curve, with each row averaged over the noisy, rainy, and low-light degradations. Average PSNR falls monotonically from 30.77~dB to 29.62~dB while LPIPS improves from 0.100 to 0.064, and the decline steepens as $\gamma$ grows. Both the direction and the curvature match \cref{cor:gamma_scaling}, in which the stochastic component $\mathcal{E}_{\mathrm{sto}}$ scales quadratically with $\gamma$. The intermediate settings are usable operating points rather than a transition between two extremes.

\begin{table}[t]
\centering
\small
\setlength{\tabcolsep}{6pt}
\renewcommand{\arraystretch}{1.15}
\begin{tabular}{lccc}
\toprule
\textbf{Setting} & \textbf{PSNR$\uparrow$} & \textbf{SSIM$\uparrow$} & \textbf{LPIPS$\downarrow$} \\
\midrule
w/o anchoring  & 31.01 & 0.920 & 0.091 \\
w/\ anchoring  & \textbf{31.12} & \textbf{0.924} & \textbf{0.080} \\
\bottomrule
\end{tabular}
\caption{\textbf{Effect of trajectory anchoring.}
Averaged over the five restoration tasks.
``w/o anchoring'' sets $\rho=0$ and ``w/ anchoring'' uses $\rho=0.2$ (\cref{cor:anchor_gain}).}
\label{tab:anchor_correction}
\end{table}

\noindent\textbf{Trajectory anchoring.}\hspace{1em}
Under deterministic sampling ($\gamma=0$), an anchoring strength of $\rho=0.2$ raises average PSNR from 31.01 to 31.12~dB and SSIM from 0.920 to 0.924 (\cref{tab:anchor_correction}), which confirms the tightening predicted by \cref{cor:anchor_gain}. LPIPS falls from 0.091 to 0.080 in the same setting. The analysis covers the distortion side alone, and the perceptual metric moves with it rather than against it.

\section{Conclusion}
\label{sec:conclusion}
This work bounded the reconstruction error of SDE-based restoration by an estimation term and a stochastic term, and showed that each admits its own remedy. A regression prediction reduced the estimation term, both as conditioning context and as a per-step anchor, while the sampling noise scale governed the stochastic term. FADIR realized both remedies within a single two-stage framework. Averaged over five restoration tasks, one trained model attained the best PSNR and SSIM among all-in-one methods at its deterministic setting, and the best LPIPS at its stochastic setting. The distortion--perception tradeoff is not removed. It becomes a coordinate that the noise scale selects at inference, with no retraining required at any point along the curve.

\section*{Acknowledgments}
The authors gratefully acknowledge the support from the National Science and Technology Council (NSTC) in Taiwan under grant numbers NSTC 114-2221-E-002-069-MY3, NSTC 113-2221-E-002-212-MY3, NSTC 115-2634-F-002-012, and NSTC 115-2218-E-A49-010, as well as the support from the Academia Sinica Scholar Award (ASSA) under grant number AS-ASSA-115-02, NTU Artificial Intelligence Center of Research Excellence, and Taiwan Centers of Excellence in Artificial Intelligence. This research was also supported by MediaTek Inc., and the NVIDIA Academic Grant Program. The authors would also like to express their appreciation for the hardware grant donation of the GPUs from NVIDIA Corporation and NVIDIA AI Technology Center (NVAITC) used in this work. Furthermore, the authors extend their gratitude to the National Center for High-Performance Computing (NCHC) for providing computational and storage resources. The authors also thank the NVIDIA Taipei-1 supercomputer for providing essential computing resources.

\bibliography{references}

@inproceedings{fu2017removing,
  title={Removing rain from single images via a deep detail network},
  author={Fu, Xueyang and Huang, Jiabin and Zeng, Delu and Huang, Yue and Ding, Xinghao and Paisley, John},
  booktitle={Proceedings of the IEEE conference on computer vision and pattern recognition},
  pages={3855--3863},
  year={2017}
}

@inproceedings{huang2021neighbor2neighbor,
  title={Neighbor2neighbor: Self-supervised denoising from single noisy images},
  author={Huang, Tao and Li, Songjiang and Jia, Xu and Lu, Huchuan and Liu, Jianzhuang},
  booktitle={Proceedings of the IEEE/CVF conference on computer vision and pattern recognition},
  pages={14781--14790},
  year={2021}
}

@article{cai2016dehazenet,
  title={Dehazenet: An end-to-end system for single image haze removal},
  author={Cai, Bolun and Xu, Xiangmin and Jia, Kui and Qing, Chunmei and Tao, Dacheng},
  journal={IEEE transactions on image processing},
  volume={25},
  number={11},
  pages={5187--5198},
  year={2016},
  publisher={IEEE}
}

@inproceedings{tao2018scale,
  title={Scale-recurrent network for deep image deblurring},
  author={Tao, Xin and Gao, Hongyun and Shen, Xiaoyong and Wang, Jue and Jia, Jiaya},
  booktitle={Proceedings of the IEEE conference on computer vision and pattern recognition},
  pages={8174--8182},
  year={2018}
}

@inproceedings{nah2017deep,
  title={Deep multi-scale convolutional neural network for dynamic scene deblurring},
  author={Nah, Seungjun and Hyun Kim, Tae and Mu Lee, Kyoung},
  booktitle={Proceedings of the IEEE conference on computer vision and pattern recognition},
  pages={3883--3891},
  year={2017}
}

@article{lore2017llnet,
  title={LLNet: A deep autoencoder approach to natural low-light image enhancement},
  author={Lore, Kin Gwn and Akintayo, Adedotun and Sarkar, Soumik},
  journal={Pattern Recognition},
  volume={61},
  pages={650--662},
  year={2017},
  publisher={Elsevier}
}

@article{luo2023image,
  title={Image restoration with mean-reverting stochastic differential equations},
  author={Luo, Ziwei and Gustafsson, Fredrik K and Zhao, Zheng and Sj{\"o}lund, Jens and Sch{\"o}n, Thomas B},
  journal={arXiv preprint arXiv:2301.11699},
  year={2023}
}

@article{luo2023controlling,
  title={Controlling vision-language models for multi-task image restoration},
  author={Luo, Ziwei and Gustafsson, Fredrik K and Zhao, Zheng and Sj{\"o}lund, Jens and Sch{\"o}n, Thomas B},
  journal={arXiv preprint arXiv:2310.01018},
  year={2023}
}

@inproceedings{luo2024photo,
  title={Photo-realistic image restoration in the wild with controlled vision-language models},
  author={Luo, Ziwei and Gustafsson, Fredrik K and Zhao, Zheng and Sj{\"o}lund, Jens and Sch{\"o}n, Thomas B},
  booktitle={Proceedings of the IEEE/CVF Conference on Computer Vision and Pattern Recognition},
  pages={6641--6651},
  year={2024}
}

@inproceedings{wang2025adapting,
  title={Adapting text-to-image generation with feature difference instruction for generic image restoration},
  author={Wang, Chao and Fan, Hehe and Yang, Huichen and Karimi, Sarvnaz and Yao, Lina and Yang, Yi},
  booktitle={Proceedings of the Computer Vision and Pattern Recognition Conference},
  pages={23539--23550},
  year={2025}
}

@inproceedings{yu2024scaling,
  title={Scaling up to excellence: Practicing model scaling for photo-realistic image restoration in the wild},
  author={Yu, Fanghua and Gu, Jinjin and Li, Zheyuan and Hu, Jinfan and Kong, Xiangtao and Wang, Xintao and He, Jingwen and Qiao, Yu and Dong, Chao},
  booktitle={Proceedings of the IEEE/CVF conference on computer vision and pattern recognition},
  pages={25669--25680},
  year={2024}
}

@inproceedings{lin2024diffbir,
  title={Diffbir: Toward blind image restoration with generative diffusion prior},
  author={Lin, Xinqi and He, Jingwen and Chen, Ziyan and Lyu, Zhaoyang and Dai, Bo and Yu, Fanghua and Qiao, Yu and Ouyang, Wanli and Dong, Chao},
  booktitle={European conference on computer vision},
  pages={430--448},
  year={2024},
  organization={Springer}
}

@inproceedings{DBLP:conf/cvpr/ZhengWYZH024,
  author       = {Dian Zheng and
                  Xiao{-}Ming Wu and
                  Shuzhou Yang and
                  Jian Zhang and
                  Jian{-}Fang Hu and
                  Wei{-}Shi Zheng},
  title        = {Selective Hourglass Mapping for Universal Image Restoration Based
                  on Diffusion Model},
  booktitle    = {{IEEE/CVF} Conference on Computer Vision and Pattern Recognition,
                  {CVPR} 2024, Seattle, WA, USA, June 16-22, 2024},
  publisher    = {{IEEE}},
  year         = {2024},
}

@inproceedings{DBLP:conf/iccv/LiCDTP25,
  author       = {Hao Li and
                  Xiang Chen and
                  Jiangxin Dong and
                  Jinhui Tang and
                  Jinshan Pan},
  title        = {FoundIR: Unleashing Million-Scale Training Data to Advance Foundation
                  Models for Image Restoration},
  booktitle    = {{IEEE/CVF} International Conference on Computer Vision, {ICCV} 2025,
                  Honolulu, HI, USA, October 19-25, 2025},
  year         = {2025},
}

@inproceedings{DBLP:conf/cvpr/LiuXYWCJ26,
  author       = {Jingren Liu and
                  Shuning Xu and
                  Qirui Yang and
                  Yun Wang and
                  Xiangyu Chen and
                  Zhong Ji},
  title        = {{FAPE-IR:} Frequency-Aware Planning and Execution Framework for All-in-One
                  Image Restoration},
  booktitle    = {{IEEE/CVF} Conference on Computer Vision and Pattern Recognition,
                  {CVPR} 2026, Denver, CO, USA, June 3-7, 2026},
  publisher    = {Computer Vision Foundation},
  year         = {2026},
}

@inproceedings{DBLP:conf/nips/YueWL23,
  author       = {Zongsheng Yue and
                  Jianyi Wang and
                  Chen Change Loy},
  editor       = {Alice Oh and
                  Tristan Naumann and
                  Amir Globerson and
                  Kate Saenko and
                  Moritz Hardt and
                  Sergey Levine},
  title        = {ResShift: Efficient Diffusion Model for Image Super-resolution by
                  Residual Shifting},
  booktitle    = {Advances in Neural Information Processing Systems 36: Annual Conference
                  on Neural Information Processing Systems 2023, NeurIPS 2023, New Orleans,
                  LA, USA, December 10 - 16, 2023},
  year         = {2023},
}

@inproceedings{DBLP:conf/cvpr/WuYSZ0Z24,
  author       = {Rongyuan Wu and
                  Tao Yang and
                  Lingchen Sun and
                  Zhengqiang Zhang and
                  Shuai Li and
                  Lei Zhang},
  title        = {SeeSR: Towards Semantics-Aware Real-World Image Super-Resolution},
  booktitle    = {{IEEE/CVF} Conference on Computer Vision and Pattern Recognition,
                  {CVPR} 2024, Seattle, WA, USA, June 16-22, 2024},
  pages        = {25456--25467},
  publisher    = {{IEEE}},
  year         = {2024},
}

@inproceedings{DBLP:conf/cvpr/SunW0LY025,
  author       = {Lingchen Sun and
                  Rongyuan Wu and
                  Zhiyuan Ma and
                  Shuaizheng Liu and
                  Qiaosi Yi and
                  Lei Zhang},
  title        = {Pixel-level and Semantic-level Adjustable Super-resolution: {A} Dual-LoRA
                  Approach},
  booktitle    = {{IEEE/CVF} Conference on Computer Vision and Pattern Recognition,
                  {CVPR} 2025, Nashville, TN, USA, June 11-15, 2025},
  pages        = {2333--2343},
  publisher    = {Computer Vision Foundation / {IEEE}},
  year         = {2025},
}

@inproceedings{tian2025degradation,
  title={Degradation-aware feature perturbation for all-in-one image restoration},
  author={Tian, Xiangpeng and Liao, Xiangyu and Liu, Xiao and Li, Meng and Ren, Chao},
  booktitle={Proceedings of the IEEE/CVF Conference on Computer Vision and Pattern Recognition},
  pages={28165--28175},
  year={2025}
}

@article{tang2025degradation,
  title={Degradation-aware residual-conditioned optimal transport for unified image restoration},
  author={Tang, Xiaole and Gu, Xiang and He, Xiaoyi and Hu, Xin and Sun, Jian},
  journal={IEEE Transactions on Pattern Analysis and Machine Intelligence},
  year={2025},
  publisher={IEEE}
}

@inproceedings{conde2024instructir,
  title={Instructir: High-quality image restoration following human instructions},
  author={Conde, Marcos V and Geigle, Gregor and Timofte, Radu},
  booktitle={European Conference on Computer Vision},
  pages={1--21},
  year={2024},
  organization={Springer}
}

@article{DBLP:journals/corr/abs-2306-13090,
  author       = {Vaishnav Potlapalli and
                  Syed Waqas Zamir and
                  Salman Khan and
                  Fahad Shahbaz Khan},
  title        = {PromptIR: Prompting for All-in-One Blind Image Restoration},
  journal      = {CoRR},
  volume       = {abs/2306.13090},
  year         = {2023},
}

@article{li2023prompt,
  title={Prompt-in-prompt learning for universal image restoration},
  author={Li, Zilong and Lei, Yiming and Ma, Chenglong and Zhang, Junping and Shan, Hongming},
  journal={Available at SSRN 6115113},
  year={2023}
}

@article{ma2023prores,
  title={Prores: Exploring degradation-aware visual prompt for universal image restoration},
  author={Ma, Jiaqi and Cheng, Tianheng and Wang, Guoli and Zhang, Qian and Wang, Xinggang and Zhang, Lefei},
  journal={arXiv preprint arXiv:2306.13653},
  year={2023}
}

@inproceedings{li2022all,
  title={All-in-one image restoration for unknown corruption},
  author={Li, Boyun and Liu, Xiao and Hu, Peng and Wu, Zhongqin and Lv, Jiancheng and Peng, Xi},
  booktitle={Proceedings of the IEEE/CVF conference on computer vision and pattern recognition},
  year={2022}
}

@inproceedings{zamir2022restormer,
  title={Restormer: Efficient transformer for high-resolution image restoration},
  author={Zamir, Syed Waqas and Arora, Aditya and Khan, Salman and Hayat, Munawar and Khan, Fahad Shahbaz and Yang, Ming-Hsuan},
  booktitle={Proceedings of the IEEE/CVF conference on computer vision and pattern recognition},
  pages={5728--5739},
  year={2022}
}

@inproceedings{zhang2023ingredient,
  title={Ingredient-oriented multi-degradation learning for image restoration},
  author={Zhang, Jinghao and Huang, Jie and Yao, Mingde and Yang, Zizheng and Yu, Hu and Zhou, Man and Zhao, Feng},
  booktitle={Proceedings of the IEEE/CVF conference on computer vision and pattern recognition},
  pages={5825--5835},
  year={2023}
}

@inproceedings{guo2024onerestore,
  title={Onerestore: A universal restoration framework for composite degradation},
  author={Guo, Yu and Gao, Yuan and Lu, Yuxu and Zhu, Huilin and Liu, Ryan Wen and He, Shengfeng},
  booktitle={European conference on computer vision},
  pages={255--272},
  year={2024},
  organization={Springer}
}

@article{DBLP:journals/tmlr/RenZWLLPTYGS26,
  author       = {Bin Ren and
                  Eduard Zamfir and
                  Zongwei Wu and
                  Yawei Li and
                  Yidi Li and
                  Danda Pani Paudel and
                  Radu Timofte and
                  Ming{-}Hsuan Yang and
                  Luc Van Gool and
                  Nicu Sebe},
  title        = {Any Image Restoration via Efficient Spatial-Frequency Degradation
                  Adaptation},
  journal      = {Trans. Mach. Learn. Res.},
  volume       = {2026},
  year         = {2026},
}

@inproceedings{DBLP:conf/iclr/0001ZKKSK25,
  author       = {Yuning Cui and
                  Syed Waqas Zamir and
                  Salman H. Khan and
                  Alois Knoll and
                  Mubarak Shah and
                  Fahad Shahbaz Khan},
  title        = {AdaIR: Adaptive All-in-One Image Restoration via Frequency Mining
                  and Modulation},
  booktitle    = {The Thirteenth International Conference on Learning Representations,
                  {ICLR} 2025, Singapore, April 24-28, 2025},
  publisher    = {OpenReview.net},
  year         = {2025},
}

@article{yu2020gradient,
  title={Gradient surgery for multi-task learning},
  author={Yu, Tianhe and Kumar, Saurabh and Gupta, Abhishek and Levine, Sergey and Hausman, Karol and Finn, Chelsea},
  journal={Advances in neural information processing systems},
  volume={33},
  pages={5824--5836},
  year={2020}
}

@article{sener2018multi,
  title={Multi-task learning as multi-objective optimization},
  author={Sener, Ozan and Koltun, Vladlen},
  journal={Advances in neural information processing systems},
  volume={31},
  year={2018}
}

@inproceedings{blau2018perception,
  title={The perception-distortion tradeoff},
  author={Blau, Yochai and Michaeli, Tomer},
  booktitle={Proceedings of the IEEE conference on computer vision and pattern recognition},
  pages={6228--6237},
  year={2018}
}

@inproceedings{arandjelovic2016netvlad,
  title={NetVLAD: CNN architecture for weakly supervised place recognition},
  author={Arandjelovic, Relja and Gronat, Petr and Torii, Akihiko and Pajdla, Tomas and Sivic, Josef},
  booktitle={Proceedings of the IEEE conference on computer vision and pattern recognition},
  pages={5297--5307},
  year={2016}
}

@article{lowe2004distinctive,
  title={Distinctive image features from scale-invariant keypoints},
  author={Lowe, David G},
  journal={International journal of computer vision},
  volume={60},
  number={2},
  pages={91--110},
  year={2004},
  publisher={Springer}
}

@inproceedings{he2016deep,
  title={Deep residual learning for image recognition},
  author={He, Kaiming and Zhang, Xiangyu and Ren, Shaoqing and Sun, Jian},
  booktitle={Proceedings of the IEEE conference on computer vision and pattern recognition},
  pages={770--778},
  year={2016}
}

@article{ba2016layer,
  title={Layer normalization},
  author={Ba, Jimmy Lei and Kiros, Jamie Ryan and Hinton, Geoffrey E},
  journal={arXiv preprint arXiv:1607.06450},
  year={2016}
}

@article{vaswani2017attention,
  title={Attention is all you need},
  author={Vaswani, Ashish and Shazeer, Noam and Parmar, Niki and Uszkoreit, Jakob and Jones, Llion and Gomez, Aidan N and Kaiser, {\L}ukasz and Polosukhin, Illia},
  journal={Advances in neural information processing systems},
  volume={30},
  year={2017}
}

@inproceedings{ronneberger2015u,
  title={U-net: Convolutional networks for biomedical image segmentation},
  author={Ronneberger, Olaf and Fischer, Philipp and Brox, Thomas},
  booktitle={International Conference on Medical image computing and computer-assisted intervention},
  pages={234--241},
  year={2015},
  organization={Springer}
}

@article{kingma2014adam,
  title={Adam: A Method for Stochastic Optimization},
  author={Kingma, Diederik P. and Ba, Jimmy},
  journal={arXiv preprint arXiv:1412.6980},
  year={2014}
}

@article{arbelaez2010contour,
  title={Contour detection and hierarchical image segmentation},
  author={Arbelaez, Pablo and Maire, Michael and Fowlkes, Charless and Malik, Jitendra},
  journal={IEEE transactions on pattern analysis and machine intelligence},
  volume={33},
  number={5},
  pages={898--916},
  year={2010},
  publisher={IEEE}
}

@article{ma2016waterloo,
  title={Waterloo exploration database: New challenges for image quality assessment models},
  author={Ma, Kede and Duanmu, Zhengfang and Wu, Qingbo and Wang, Zhou and Yong, Hongwei and Li, Hongliang and Zhang, Lei},
  journal={IEEE Transactions on Image Processing},
  volume={26},
  number={2},
  pages={1004--1016},
  year={2016},
  publisher={IEEE}
}

@inproceedings{martin2001database,
  title={A database of human segmented natural images and its application to evaluating segmentation algorithms and measuring ecological statistics},
  author={Martin, David and Fowlkes, Charless and Tal, Doron and Malik, Jitendra},
  booktitle={Proceedings eighth IEEE international conference on computer vision. ICCV 2001},
  volume={2},
  pages={416--423},
  year={2001},
  organization={Ieee}
}

@article{yang2019joint,
  title={Joint rain detection and removal from a single image with contextualized deep networks},
  author={Yang, Wenhan and Tan, Robby T and Feng, Jiashi and Guo, Zongming and Yan, Shuicheng and Liu, Jiaying},
  journal={IEEE transactions on pattern analysis and machine intelligence},
  volume={42},
  number={6},
  pages={1377--1393},
  year={2019},
  publisher={IEEE}
}

@article{li2018benchmarking,
  title={Benchmarking single-image dehazing and beyond},
  author={Li, Boyi and Ren, Wenqi and Fu, Dengpan and Tao, Dacheng and Feng, Dan and Zeng, Wenjun and Wang, Zhangyang},
  journal={IEEE transactions on image processing},
  volume={28},
  number={1},
  pages={492--505},
  year={2018},
  publisher={IEEE}
}

@article{wei2018deep,
  title={Deep retinex decomposition for low-light enhancement},
  author={Wei, Chen and Wang, Wenjing and Yang, Wenhan and Liu, Jiaying},
  journal={arXiv preprint arXiv:1808.04560},
  year={2018}
}

@book{gonzalez2009digital,
  title={Digital image processing},
  author={Gonzalez, Rafael C},
  year={2009},
  publisher={Pearson education india}
}

@article{wang2004image,
  title={Image quality assessment: from error visibility to structural similarity},
  author={Wang, Zhou and Bovik, Alan C and Sheikh, Hamid R and Simoncelli, Eero P},
  journal={IEEE transactions on image processing},
  volume={13},
  number={4},
  pages={600--612},
  year={2004},
  publisher={IEEE}
}

@inproceedings{zhang2018unreasonable,
  title={The unreasonable effectiveness of deep features as a perceptual metric},
  author={Zhang, Richard and Isola, Phillip and Efros, Alexei A and Shechtman, Eli and Wang, Oliver},
  booktitle={Proceedings of the IEEE conference on computer vision and pattern recognition},
  pages={586--595},
  year={2018}
}

@inproceedings{yang2022maniqa,
  title     = {MANIQA: Multi-Dimension Attention Network for No-Reference Image Quality Assessment},
  author    = {Yang, Sidi and Wu, Tianhe and Shi, Shuwei and Lao, Shanshan and Gong, Yuan and Cao, Mingdeng and Wang, Jiahao and Yang, Yujiu},
  booktitle = {Proceedings of the IEEE/CVF Conference on Computer Vision and Pattern Recognition Workshops (CVPRW)},
  pages     = {1191--1200},
  year      = {2022}
}

@inproceedings{ke2021musiq,
  title     = {MUSIQ: Multi-Scale Image Quality Transformer},
  author    = {Ke, Junjie and Wang, Qifei and Wang, Yilin and Milanfar, Peyman and Yang, Feng},
  booktitle = {Proceedings of the IEEE/CVF International Conference on Computer Vision (ICCV)},
  pages     = {5148--5157},
  year      = {2021}
}

@inproceedings{wang2023exploring,
  title     = {Exploring CLIP for Assessing the Look and Feel of Images},
  author    = {Wang, Jianyi and Chan, Kelvin C. K. and Loy, Chen Change},
  booktitle = {Proceedings of the AAAI Conference on Artificial Intelligence},
  volume    = {37},
  pages     = {2555--2563},
  year      = {2023}
}

\twocolumn[{%
  \begin{center}
    {\fontsize{16}{20}\selectfont\bfseries
    Fidelity-Aware Diffusion for All-in-One Image Restoration\\
    Technical Appendix\par}
    \vspace{1.5em}
  \end{center}
}]
\appendix
\section{Derivation Details}
\label{sec:derivation_details}

\begin{table*}[p]
\centering
\small
\renewcommand{\arraystretch}{1.15}
\begin{tabular}{l| p{9cm}}
    \specialrule{1.2pt}{0pt}{0pt}
    \textbf{Symbol} & \textbf{Description} \\
    \specialrule{1.2pt}{0pt}{0pt}
    LQ / HQ & Low-quality (degraded) / high-quality (clean). \\
    $I_{\mathrm{LQ}}\in \mathbb{R}^{H\times W\times 3}$ & Degraded input image. \\
    $I_{\mathrm{HQ}}\in \mathbb{R}^{H\times W\times 3}$ & Ground-truth image. \\
    $\hat{I}_{\mathrm{HQ}}\in \mathbb{R}^{H\times W\times 3}$ & Prediction from the regression restorer. \\
    $\lVert u\rVert=\sqrt{u^\top u}=\sqrt{\sum_i u_i^2}$ & Euclidean ($\ell_2$) norm of vector $u$. \\
    $\lVert u\rVert_1 = \sum_i |u_i|$ & $\ell_1$ norm of vector $u$. \\
    $\lVert\cdot\rVert_{L^2} = \sqrt{\mathbb{E}[\lVert\cdot\rVert^2]}$ & $L^2$ norm on random vectors. \\
    \midrule
    $\mathcal{S}=\{d_i\}_{i=1}^K $ &  Set of degradation types. \\ 
    $\mathcal{D}(\cdot)$ & Degradation operator. \\
    $\mathcal{F}(\cdot)$ & All-in-One Image Restoration model. \\
    $\mathcal{R}(\cdot)$ & Regression restorer.\\
    \midrule
    $\mathbf{x}_0$ & Clean image in the diffusion formulation ($\mathbf{x}_0=I_{\mathrm{HQ}}$). \\
    $\mathbf{x}_t$ & Perturbed diffusion state at timestep $t$. \\
    $\tilde{\mathbf{x}}_t$ & Reverse diffusion state at timestep $t$. \\
    $\hat{\mathbf{x}}_t$ & Clean-image estimate at timestep $t$. \\
    $\mathbf{h}_t$ & Features from which the estimator forms $\hat{\mathbf{x}}_t$, computed from $(\tilde{\mathbf{x}}_t,\mathbf{y},t)$. \\
    $\mathbf{x}_t^\star$ & Oracle state on the deterministic trajectory at timestep $t$. \\
    $\mathbf{y}$ & Target mean in the mean-reverting SDE (in IR-SDE, $\mathbf{y}=I_{\mathrm{LQ}}$). \\
    $\theta_t$, $\sigma_t$ & Drift and diffusion coefficients of the mean-reverting SDE. \\
    $\bar{\theta}_t=\int_0^t\theta_s\,ds$, $\theta'_t=\int_{t-1}^{t}\theta_s\,ds$ & Accumulated drift up to step $t$ and within step $t$. \\
    $\lambda^2$ & Stationary variance of the forward SDE. \\
    $v_t$ & Variance of the forward marginal at timestep $t$. \\
    $T$ & Number of reverse steps. \\
    $\bm{\epsilon}_t$ & Gaussian noise sampled at diffusion step $t$. \\
    $\tilde{\bm{\mu}}_t$, $\tilde{\beta}_t$ & Mean and variance of the posterior sampling distribution. \\
    $\tilde{\epsilon}_\phi(\mathbf{x}_t, \mathbf{y}, c, t)$ & Noise prediction network at timestep $t$. \\
    $\hat{\mathbf{x}}_{\phi}(\mathbf{x},\mathbf{y},t)$ & Clean-image estimator induced by $\tilde{\epsilon}_\phi$, evaluated at state $\mathbf{x}$. \\
    $a_t$, $b_t$ & Coefficients of the posterior sampling update. \\
    $A_t=\prod_{s=2}^{t-1}a_s$ & Propagation factor from unrolling the recursion, with $A_2=1$. \\
    $\hat{\mathbf{x}}_R = \mathcal{R}(I_{\mathrm{LQ}})$ & Regression prediction used as the anchor. \\
    $\bm{e}_R = \hat{\mathbf{x}}_R - \mathbf{x}_0$ & Error of the regression prediction. \\
    $\bm{e}_t = \hat{\mathbf{x}}_t - \mathbf{x}_0$ & Per-step estimation error at timestep $t$. \\
    $\bm{\delta}_t = \tilde{\mathbf{x}}_t - \mathbf{x}_t^\star$ & Deviation of the reverse state from the oracle trajectory. \\
    \midrule
    $\gamma$ & Per-step noise scale. \\
    $\rho$ & Trajectory anchoring strength. \\
    $\mathbf{c}_{\mathrm{g}}\in \mathbb{R}^{C}$ & Global context vector summarizing scene-level statistics. \\
    $\mathbf{c}_{\mathrm{l}}\in \mathbb{R}^{H'\times W'\times C}$ & Local context map preserving spatial structural cues. \\
    $c=(\mathbf{c}_{\mathrm{g}},\mathbf{c}_{\mathrm{l}})$ & Combined context supplied to the score network. \\
    $\hat{\mathbf{x}}_t^{(c)}$, $\bm{e}_t^{(c)}$ & Clean-image estimate conditioned on context $c$ and its error. \\
    $\hat{\mathbf{x}}_t^{\rho}$, $\bm{e}_t^{\rho}$ & Anchored clean-image estimate and its error. \\
    $\rho_t^\star$ & Optimal anchoring strength at step $t$. \\
    $\{\mathbf{p}_i\}_{i=1}^K$ & Set of learnable degradation prompt vectors. \\
    $\mathcal{E}_{\mathrm{est}}$ & Estimation term in error decomposition of posterior sampling. \\
    $\mathcal{E}_{\mathrm{sto}}$ & Stochastic term in error decomposition of posterior sampling. \\
    \specialrule{1.2pt}{0pt}{0pt}
\end{tabular}
\caption{List of symbols and their corresponding descriptions.}
\label{tab:app_symbols}
\end{table*}
\subsection{List of Symbols}
This section summarizes the notations employed in both the main paper and appendix. \cref{tab:app_symbols} provides a consolidated overview with brief descriptions.

\subsection{Proofs}
\begin{proof}[Proof of Proposition~1]
Recall the reverse update of Eq.~(5) with noise scale $\gamma$, alongside the oracle
trajectory that substitutes the true $\mathbf{x}_0$ for $\hat{\mathbf{x}}_t$ and sets
$\gamma=0$:
\begin{align}
\label{eq:reverse_update}
\tilde{\mathbf{x}}_{t-1}
&= a_t(\tilde{\mathbf{x}}_t-\mathbf{y})
 + b_t(\hat{\mathbf{x}}_t-\mathbf{y})
 + \mathbf{y}
 + \gamma\sqrt{\tilde{\beta}_t}\,\bm{\epsilon}_t , \\
\label{eq:reverse_update_oracle}
\mathbf{x}_{t-1}^\star
&= a_t(\mathbf{x}_t^\star-\mathbf{y})
 + b_t(\mathbf{x}_0-\mathbf{y})
 + \mathbf{y},
\quad \mathbf{x}^\star_T=\mathbf{y},
\end{align}
where $\hat{\mathbf{x}}_t=\hat{\mathbf{x}}_{\phi}(\tilde{\mathbf{x}}_t,\mathbf{y},t)$ is the
clean-image estimate produced at the state actually visited by the reverse process.
 
\paragraph{Step 1: Endpoint coefficients and the deviation recursion.}
Since $\bar{\theta}_0=0$ and $\theta'_1=\bar{\theta}_1-\bar{\theta}_0=\bar{\theta}_1$, the
coefficients degenerate at $t=1$ to $a_1=0$, $b_1=1$ and $\tilde{\beta}_1=0$, so
\cref{eq:reverse_update} collapses to a single estimator evaluation
$\tilde{\mathbf{x}}_0=\hat{\mathbf{x}}_1$ and \cref{eq:reverse_update_oracle} to
$\mathbf{x}^\star_0=\mathbf{x}_0$. For every $s\ge 2$ we have $\bar{\theta}_{s-1}>0$ and
hence $a_s>0$, while $b_t>0$ throughout. The propagation factor
$A_t=\prod_{s=2}^{t-1}a_s$ (empty product $A_2=1$) therefore satisfies $A_tb_t>0$ for all
$t\ge 2$, and the degenerate $a_1$ never enters what follows. Writing
$\bm{\delta}_t=\tilde{\mathbf{x}}_t-\mathbf{x}^\star_t$ and
$\bm{e}_t=\hat{\mathbf{x}}_t-\mathbf{x}_0$, subtracting
\cref{eq:reverse_update_oracle} from \cref{eq:reverse_update} yields
\begin{equation}
\label{eq:delta_recursion}
\bm{\delta}_{t-1}
= a_t\bm{\delta}_t + b_t\bm{e}_t + \gamma\sqrt{\tilde{\beta}_t}\,\bm{\epsilon}_t ,
\quad t=T,T-1,\dots,2 .
\end{equation}
The recursion stops at $\bm{\delta}_1$. The transition to the output is treated separately in Step~3, since at $t=1$ the state enters only through the estimator and not linearly.
 
\paragraph{Step 2: Unrolling and separating the two error groups.}
Iterating \cref{eq:delta_recursion} from $t=T$ down to $t=2$ yields
\begin{equation}
\label{eq:delta_unrolled}
\bm{\delta}_1
= A_{T+1}\bm{\delta}_T
+ \sum_{t=2}^{T} A_t
  \bigl( b_t\bm{e}_t + \gamma\sqrt{\tilde{\beta}_t}\,\bm{\epsilon}_t \bigr),
A_{T+1}=\prod_{s=2}^{T}a_s ,
\end{equation}
where the initial deviation is purely stochastic:
$\bm{\delta}_T=\tilde{\mathbf{x}}_T-\mathbf{x}^\star_T=\gamma\sqrt{v_T}\,\bm{\epsilon}$
with $v_T=\lambda^2(1-e^{-2\bar{\theta}_T})$ the variance of the forward marginal at
timestep~$T$. Grouping \cref{eq:delta_unrolled} into an estimation part and a noise part
and applying the triangle inequality in $L^2$ twice, once to separate the groups and once
inside the estimation group using $A_tb_t>0$, produces
\begin{equation}
\label{eq:delta1_bound}
\lVert\bm{\delta}_1\rVert_{L^2}
\le
\sum_{t=2}^{T}A_tb_t\lVert\bm{e}_t\rVert_{L^2}
+
\gamma\sqrt{n\Bigl( A_{T+1}^{2}v_T + \sum_{t=2}^{T}A_t^{2}\tilde{\beta}_t \Bigr)} .
\end{equation}
The noise group is evaluated exactly: $\bm{\epsilon}$ and
$\{\bm{\epsilon}_t\}_{t=2}^{T}$ are mutually independent, zero-mean and isotropic with
$\mathbb{E}[\lVert\bm{\epsilon}_t\rVert^2]=n$, and they propagate through the
deterministic coefficients $A_t$, so all cross terms vanish. Since the two groups are separated by the triangle inequality rather than by expanding the cross terms
$\mathbb{E}[\bm{e}_t^{\top}\bm{\epsilon}_s]$, no independence between the estimation
errors and the injected noises is assumed anywhere in the argument.
 
\paragraph{Step 3: Terminal evaluation and collection.}
By Step~1, $\tilde{\mathbf{x}}_0=\hat{\mathbf{x}}_{\phi}(\tilde{\mathbf{x}}_1,\mathbf{y},1)$.
Writing $\hat{\mathbf{x}}^\star_1=\hat{\mathbf{x}}_{\phi}(\mathbf{x}^\star_1,\mathbf{y},1)$ and
$\bm{e}^\star_1=\hat{\mathbf{x}}^\star_1-\mathbf{x}_0$, and inserting
$\hat{\mathbf{x}}^\star_1$,
\begin{equation}
\label{eq:terminal_split}
\tilde{\mathbf{x}}_0-\mathbf{x}_0
= \bigl(
    \hat{\mathbf{x}}_{\phi}(\tilde{\mathbf{x}}_1,\mathbf{y},1)
    - \hat{\mathbf{x}}_{\phi}(\mathbf{x}^\star_1,\mathbf{y},1)
  \bigr)
+ \bm{e}^\star_1 .
\end{equation}
The $L_1$-Lipschitz assumption on $\hat{\mathbf{x}}_{\phi}$ in its state argument at the
final step holds pointwise and therefore in $L^2$, bounding the first bracket by
$L_1\lVert\bm{\delta}_1\rVert_{L^2}$. The triangle inequality applied to
\cref{eq:terminal_split}, followed by \cref{eq:delta1_bound}, then leads to
\begin{equation}
\label{eq:collected}
\resizebox{0.92\columnwidth}{!}{$
\lVert\tilde{\mathbf{x}}_0-\mathbf{x}_0\rVert_{L^2}
\le
\underbrace{
  \lVert\bm{e}^\star_1\rVert_{L^2}
  + L_1\!\sum_{t=2}^{T}\!A_tb_t\lVert\bm{e}_t\rVert_{L^2}
}_{\sqrt{\mathcal{E}_{\mathrm{est}}}}
+
\underbrace{
  L_1\gamma\sqrt{n\bigl(A_{T+1}^{2}v_T+\sum_{t=2}^{T}A_t^{2}\tilde{\beta}_t\bigr)}
}_{\sqrt{\mathcal{E}_{\mathrm{sto}}}} ,
$}
\end{equation}
and squaring both sides is Eq.~(6) with $\mathcal{E}_{\mathrm{est}}$ and
$\mathcal{E}_{\mathrm{sto}}$ as stated in Proposition~1.
\end{proof}

\begin{proof}[Proof of Corollary~1]
In
$\mathcal{E}_{\mathrm{sto}}$
the noise scale appears only as the factor $\gamma^{2}$, and every remaining quantity is
independent of it, so $\mathcal{E}_{\mathrm{sto}}(\gamma)=\gamma^{2}\mathcal{E}_{\mathrm{sto}}(1)$.
The claimed $(1-\gamma'^{2})$ reduction and the vanishing at $\gamma=0$ follow at once.
\end{proof}

\begin{proof}[Proof of Corollary~2]
Both estimates are formed from the same features $\mathbf{h}_t$, the conditioned one
additionally receiving $c$. Applying the law of total variance conditionally on
$\mathbf{h}_t$,
\begin{equation}
\label{eq:total_variance}
\mathrm{Var}(\mathbf{x}_0\mid\mathbf{h}_t)
=
\mathbb{E}_{c}\!\left[\mathrm{Var}(\mathbf{x}_0\mid\mathbf{h}_t,c)\right]
+
\mathrm{Var}_{c}\!\left[\hat{\mathbf{x}}_t^{(c)}\right],
\end{equation}
where $\mathbb{E}_c$ and $\mathrm{Var}_c$ are taken conditionally on $\mathbf{h}_t$. Take
the trace of both sides and then the expectation over $\mathbf{h}_t$. Since the mean
squared error of a conditional-mean estimator equals its total conditional variance, the
first two terms become $\mathbb{E}[\lVert\bm{e}_t\rVert^2]$ and
$\mathbb{E}[\lVert\bm{e}_t^{(c)}\rVert^2]$. The third becomes
$\mathbb{E}[\lVert\hat{\mathbf{x}}_t^{(c)}-\hat{\mathbf{x}}_t\rVert^2]$, since
$\mathbb{E}[\hat{\mathbf{x}}_t^{(c)}\mid\mathbf{h}_t]=\hat{\mathbf{x}}_t$ by the tower
property. Rearranging gives Eq.~(7), with equality if and only if
$\mathrm{Var}_{c}[\hat{\mathbf{x}}_t^{(c)}]=0$ almost surely, that is, when $c$ leaves the
estimate unchanged.
 
The argument does not depend on $t$ and applies at the final step with the features
$\mathbf{h}^{\star}_1$ formed from $\mathbf{x}^{\star}_1$, giving the corresponding
reduction for $\lVert\bm{e}^{\star}_1\rVert_{L^2}$. Since
$\sqrt{\mathcal{E}_{\mathrm{est}}}$ in \cref{eq:collected} is a sum of
$\lVert\bm{e}^{\star}_1\rVert_{L^2}$ and the $\lVert\bm{e}_t\rVert_{L^2}$ with
non-negative coefficients $1$ and $L_1A_tb_t$, it is non-decreasing in each of them, so
substituting the reduced errors does not increase $\mathcal{E}_{\mathrm{est}}$.
\end{proof}

\begin{proof}[Proof of Corollary~3]
Recall that $\langle\boldsymbol{e}_t,\boldsymbol{e}_R\rangle = \mathbb{E}[\boldsymbol{e}_t^\top \boldsymbol{e}_R]$,
and write the anchored error as $\boldsymbol{e}_t^{\rho} = \boldsymbol{e}_t - \rho\boldsymbol{d}_t$,
where $\boldsymbol{d}_t = \boldsymbol{e}_t - \boldsymbol{e}_R$. Taking the expected squared norm yields
\begin{equation}
\label{eq:anchor_mse}
\mathbb{E}\!\left[\|\boldsymbol{e}_t^{\rho}\|^2\right]
=
\mathbb{E}\!\left[\|\boldsymbol{e}_t\|^2\right]
-
2\rho\,\langle\boldsymbol{e}_t,\boldsymbol{d}_t\rangle
+
\rho^2\,\mathbb{E}\!\left[\|\boldsymbol{d}_t\|^2\right],
\end{equation}
a quadratic in $\rho$ that is convex since its leading coefficient $\mathbb{E}[\lVert\boldsymbol{d}_t\rVert^2]$ is non-negative.
Assuming it is strictly positive, such that $\boldsymbol{e}_t \neq \boldsymbol{e}_R$ with
positive probability, setting the derivative to zero yields the unique minimizer
\begin{equation}
\label{eq:anchor_opt}
\rho_t^{\star}
=
\frac{\mathbb{E}\!\left[\|\boldsymbol{e}_t\|^2\right] - \langle\boldsymbol{e}_t,\boldsymbol{e}_R\rangle}
{\mathbb{E}\!\left[\|\boldsymbol{e}_t-\boldsymbol{e}_R\|^2\right]} .
\end{equation}

\noindent Since \cref{eq:anchor_mse} is a parabola symmetric about $\rho_t^{\star}$,
its value at $\rho=2\rho_t^{\star}$ equals its value at $\rho=0$, so
$\mathbb{E}[\|\boldsymbol{e}_t^{\rho}\|^2] \le \mathbb{E}[\|\boldsymbol{e}_t\|^2]$ for
all $\rho \in [0,\,2\rho_t^{\star}]$, strictly on the interior. This interval is
non-degenerate precisely when
$\langle\boldsymbol{e}_t,\boldsymbol{e}_R\rangle < \mathbb{E}[\|\boldsymbol{e}_t\|^2]$,
that is, when the regression error is not already aligned with $\boldsymbol{e}_t$. Since $\rho$ is restricted to $[0,1]$ in practice, the guaranteed range is
$[0,\,\min\{1,\,2\rho_t^{\star}\}]$.

\noindent Finally, $\hat{\mathbf{x}}_R$ is computed once and held fixed throughout
sampling, so it is independent of the injected noises and leaves $a_t$, $b_t$, $A_t$,
and $\mathcal{E}_{\mathrm{sto}}$ unchanged. Anchoring modifies only the per-step
estimation error. Since the bound on $\mathcal{E}_{\mathrm{est}}$ in Eq.~(6) is
non-decreasing in each $\mathbb{E}[\|\boldsymbol{e}_t\|^2]$ for $A_tb_t>0$, substituting
the reduced anchored error produces
$\mathcal{E}_{\mathrm{est}}^{\rho} \le \mathcal{E}_{\mathrm{est}}$.
\end{proof}

\section{Implementation Details}
\label{sec:implementation_details}

\subsection{Datasets}
\label{sec:datasets}
We follow the dataset splits listed in the main paper.
For the denoising task, additive Gaussian noise with noise levels $\sigma \in \{15, 25, 50\}$ is applied to RGB images in the range $[0,255]$. Since the number of samples varies across datasets, sampling directly from the combined pool would bias training toward degradations with larger datasets. To address this issue, we first uniformly sample a degradation type for each training instance and then randomly select an image from the corresponding dataset. This strategy ensures balanced exposure to different degradation types during training.
Separately, for the controllability study in \cref{sec:controllable_degradation_removal}, we train an additional model on the four single-degradation subsets of CDD-11~\cite{guo2024onerestore} (rain, haze, snow, and low-light), whose image pairs have a resolution of $1080\times720$. Composite degradations are never seen during training and are used only at inference.

\subsection{Training Settings and Hyperparameters}
Training images are randomly cropped to $256 \times 256$ patches and augmented with random horizontal and vertical flips.
The first-stage regression restorer is trained with a batch size of 64 using the Adam optimizer~\cite{kingma2014adam} with parameters $\beta_1=0.5$ and $\beta_2=0.9$, together with a cosine learning rate scheduler. The initial learning rate is set to $1\times10^{-4}$ and decays to a minimum of $1\times10^{-5}$ over a total of 1.4M iterations.
The second-stage diffusion model is trained with a batch size of 16, also using the Adam optimizer with $\beta_1=0.9$ and $\beta_2=0.99$. The initial learning rate starts at $2\times10^{-4}$ and decays to a minimum of $1\times10^{-6}$ over 1M iterations. Training the regression restorer takes approximately five days on eight NVIDIA Ada6000 GPUs, while the second stage requires approximately two days.

\subsection{Inference Settings}
At inference, a lightweight ResNet-based~\cite{he2016deep} degradation classifier first predicts the degradation type of the input and selects the corresponding learnable prompt, which drives the regression restorer to produce the  initial high-quality estimate $\hat{I}_{\mathrm{HQ}}$. 
The diffusion model then uses this estimate as an informative condition over $T$ reverse steps ($T = 100$ by default; \cref{sec:runtime_analysis} reports a 5-step setting), where the noise scale $\gamma$ of the controllable posterior sampling (Section~3.7) sets the distortion--perception tradeoff.
The degradation prompt can alternatively be specified manually, enabling flexible, user-defined restoration, as demonstrated in \cref{sec:controllable_degradation_removal}.

\begin{table*}[t]
\centering
\small
\renewcommand{\arraystretch}{1.15}
\setlength{\tabcolsep}{1.9pt}
\begin{tabular}{l *{12}{c}}
\toprule
\multirow{3}{*}{\textbf{Setting}}
  & \multicolumn{2}{c}{\textbf{Dehazing}}
  & \multicolumn{2}{c}{\textbf{Deraining}}
  & \multicolumn{2}{c}{\textbf{Denoising}}
  & \multicolumn{2}{c}{\textbf{Deblurring}}
  & \multicolumn{2}{c}{\textbf{Low-light}}
  & \multicolumn{2}{c}{\textbf{Average}} \\
\cmidrule(lr){2-3}\cmidrule(lr){4-5}\cmidrule(lr){6-7}\cmidrule(lr){8-9}\cmidrule(lr){10-11}\cmidrule(lr){12-13}
  & \multicolumn{2}{c}{SOTS}
  & \multicolumn{2}{c}{Rain100L}
  & \multicolumn{2}{c}{CBSD68}
  & \multicolumn{2}{c}{GoPro}
  & \multicolumn{2}{c}{LOL-v1}
  & \multicolumn{2}{c}{} \\
  & PSNR & LPIPS
  & PSNR & LPIPS
  & PSNR & LPIPS
  & PSNR & LPIPS
  & PSNR & LPIPS
  & PSNR & LPIPS \\
\midrule
Res.         & \underline{32.21} & \underline{0.012} & \underline{37.37} & \underline{0.015} & \textbf{31.44} & \underline{0.108} & \underline{30.76} & \underline{0.121} & 23.47 & \underline{0.105} & \underline{31.05} & \underline{0.072} \\
FADIR (S.S.) & 32.09 & \textbf{0.011} & 36.74 & \underline{0.015} & 29.85 & \textbf{0.084} & 29.85 & \textbf{0.095} & \textbf{23.59} & \textbf{0.091} & 30.42 & \best{0.059} \\
FADIR (D.S.) & \textbf{32.35} & \textbf{0.011} & \textbf{37.44} & \textbf{0.014} & \textbf{31.44} & 0.133 & \textbf{30.82} & 0.131 & \underline{23.54} & 0.113 & \best{31.12} & 0.080 \\
\bottomrule
\end{tabular}
\caption{
\textbf{Contribution of the diffusion stage.} Res.\ denotes the standalone first-stage regression restorer. Deterministic sampling (D.S.) matches or improves its PSNR across all tasks, while stochastic sampling (S.S.) consistently matches or improves LPIPS.
}
\label{tab:two_stage}
\end{table*}

\section{Additional Experimental Results}
\label{sec:additional_experimental_results}

\subsection{Analysis of the Two-Stage Framework}
Corollary~2 in the main paper quantifies the benefit of conditioning the diffusion stage on context. We now measure the reverse effect by evaluating the first-stage restorer (Res.) on its own. As reported in Table~\ref{tab:two_stage}, the restorer alone reaches 31.05\,dB, which establishes the fidelity level of the framework. Deterministic sampling raises the average PSNR to 31.12\,dB and matches or exceeds the restorer on every task, while stochastic sampling lowers the average LPIPS from 0.072 to 0.059 and matches or improves it on every task. The restorer alone has no perceptual operating point; the diffusion stage contributes this end of the tradeoff without falling below the restorer's fidelity at the other end. The PSNR gain under deterministic sampling is small and uniform, consistent with a bound on $\mathcal{E}_{\mathrm{est}}$ that tightens without a guaranteed rate. At $\gamma = 0$ the average LPIPS (0.080) is slightly higher than that of the restorer (0.072), as the perceptual end is reached through $\gamma$ rather than at the deterministic setting.

\paragraph{Global and local context.} In Table~3 of the main paper, combining both embeddings does not yield an additive PSNR gain over either embedding alone. Both embeddings encode the same degradation statistics: $\mathbf{c}_\mathrm{g}$ is the average-pooled $\mathbf{c}_\mathrm{l}$, and both are derived from the same regression prediction, which is why either alone recovers nearly the full 0.90\,dB gain. They differ in reach: the global token conditions the whole image, whereas the local map conditions specific regions (Fig.~4 of the main paper). This difference improves structure and texture rather than pixel-level error, which is reflected in the best SSIM (0.920) and LPIPS (0.091) of the combined variant.

\begin{table*}[t]
\centering
\small
\renewcommand{\arraystretch}{1.15}
\setlength{\tabcolsep}{1.5pt}
\begin{tabular}{l *{18}{c}}
\toprule
\multirow{3}{*}{\textbf{Method}}
  & \multicolumn{3}{c}{\textbf{Dehazing}}
  & \multicolumn{3}{c}{\textbf{Deraining}}
  & \multicolumn{3}{c}{\textbf{Denoising}}
  & \multicolumn{3}{c}{\textbf{Deblurring}}
  & \multicolumn{3}{c}{\textbf{Low-light}}
  & \multicolumn{3}{c}{\textbf{Average}} \\
\cmidrule(lr){2-4}\cmidrule(lr){5-7}\cmidrule(lr){8-10}\cmidrule(lr){11-13}\cmidrule(lr){14-16}\cmidrule(lr){17-19}
  & \multicolumn{3}{c}{SOTS}
  & \multicolumn{3}{c}{Rain100L}
  & \multicolumn{3}{c}{CBSD68 ($\sigma=25$)}
  & \multicolumn{3}{c}{GoPro}
  & \multicolumn{3}{c}{LOL-v1}
  & \multicolumn{3}{c}{} \\
  & MAN. & MUS. & CLIP.
  & MAN. & MUS. & CLIP.
  & MAN. & MUS. & CLIP.
  & MAN. & MUS. & CLIP.
  & MAN. & MUS. & CLIP.
  & MAN. & MUS. & CLIP. \\
\midrule
DA-RCOT
  & \underline{0.443} & 66.27 & 0.467
  & \textbf{0.512} & \textbf{70.79} & \textbf{0.759}
  & 0.455 & \textbf{70.01} & \underline{0.710}
  & \underline{0.174} & \underline{37.43} & 0.215
  & \underline{0.459} & \underline{69.94} & 0.433
  & \underline{0.409} & \underline{62.89} & 0.517 \\
DFPIR
  & 0.436 & \underline{67.93} & \underline{0.508}
  & 0.508 & \underline{70.70} & 0.744
  & \underline{0.456} & 69.46 & \textbf{0.717}
  & 0.168 & 36.82 & \underline{0.228}
  & 0.383 & 62.04 & \textbf{0.498}
  & 0.390 & 61.39 & \underline{0.539} \\
\rowcolor{gray!12}
\textbf{Ours}
  & \textbf{0.453} & \textbf{67.98} & \textbf{0.537}
  & \underline{0.509} & 70.60 & \underline{0.751}
  & \textbf{0.477} & \underline{69.67} & 0.706
  & \textbf{0.180} & \textbf{42.04} & \textbf{0.242}
  & \textbf{0.564} & \textbf{73.87} & \underline{0.467}
  & \best{0.437} & \best{64.83} & \best{0.541} \\
\bottomrule
\end{tabular}
\caption{\textbf{Non-reference perceptual quality.}
Results on five restoration tasks are reported as MANIQA (MAN.)$\uparrow$\,/\,MUSIQ (MUS.)$\uparrow$\,/\,CLIPIQA (CLIP.)$\uparrow$, with stochastic sampling ($\gamma=1$) for FADIR.}
\label{tab:app_nriqa}
\end{table*}

\begin{table*}[t]
\centering
\small
\renewcommand{\arraystretch}{1.15}
\setlength{\tabcolsep}{1.5pt}
\begin{tabular}{l *{18}{c}}
\toprule
\multirow{3}{*}{\textbf{Method}}
  & \multicolumn{3}{c}{\textbf{Dehazing}}
  & \multicolumn{3}{c}{\textbf{Deraining}}
  & \multicolumn{3}{c}{\textbf{Denoising}}
  & \multicolumn{3}{c}{\textbf{Deblurring}}
  & \multicolumn{3}{c}{\textbf{Low-light}}
  & \multicolumn{3}{c}{\textbf{Average}} \\
\cmidrule(lr){2-4}\cmidrule(lr){5-7}\cmidrule(lr){8-10}\cmidrule(lr){11-13}\cmidrule(lr){14-16}\cmidrule(lr){17-19}
  & \multicolumn{3}{c}{SOTS}
  & \multicolumn{3}{c}{Rain100L}
  & \multicolumn{3}{c}{CBSD68 ($\sigma=25$)}
  & \multicolumn{3}{c}{GoPro}
  & \multicolumn{3}{c}{LOL-v1}
  & \multicolumn{3}{c}{} \\
  & PSNR & SSIM & LPIPS
  & PSNR & SSIM & LPIPS
  & PSNR & SSIM & LPIPS
  & PSNR & SSIM & LPIPS
  & PSNR & SSIM & LPIPS
  & PSNR & SSIM & LPIPS \\
\midrule
\multicolumn{19}{l}{\textit{Regression-based Methods}} \\
\midrule
AirNet
  & 21.04 & 0.884 & 0.077
  & 32.98 & 0.951 & 0.058
  & 30.91 & 0.882 & 0.102
  & 24.35 & 0.781 & 0.189
  & 18.18 & 0.735 & 0.122
  & 25.49 & 0.847 & 0.110 \\
Restormer
  & 24.09 & 0.927 & 0.065
  & 34.81 & 0.971 & 0.045
  & 30.78 & 0.876 & 0.095
  & 27.22 & 0.829 & 0.174
  & 20.41 & 0.806 & 0.109
  & 27.46 & 0.881 & 0.098 \\
IDR
  & 25.24 & 0.943 & 0.052
  & 35.63 & 0.965 & 0.043
  & \textbf{31.60} & \textbf{0.887} & \underline{0.092}
  & 27.87 & 0.846 & 0.178
  & 21.34 & 0.826 & \underline{0.108}
  & 28.34 & 0.893 & 0.095 \\
\midrule
\multicolumn{19}{l}{\textit{Large-scale Restoration Models}} \\
FAPE-IR & 28.46 & 0.909 & 0.063 & 31.39 & 0.913 & 0.049 & 28.97 & 0.830 & 0.107 & 25.97 & 0.791 & 0.230 & 23.52 & 0.818 & 0.132 & 27.66 & 0.852 & 0.116 \\
FAPE-IR$^{\dagger}$ & 29.78 & 0.917 & 0.063 & 31.56 & 0.915 & 0.048 & 29.04 & 0.832 & 0.108 & 26.00 & 0.792 & 0.230 & \textbf{24.10} & 0.819 & 0.134 & 28.10 & 0.855 & 0.117 \\
FoundIR & 19.59 & 0.865 & 0.089 & 29.60 & 0.917 & 0.122 & 24.48 & 0.572 & 0.385 & 25.87 & 0.797 & 0.270 & 12.87 & 0.606 & 0.276 & 22.48 & 0.751 & 0.228 \\
FoundIR$^{\dagger}$ & 29.78 & 0.973 & 0.013 & 36.30 & 0.974 & 0.022 & 31.08 & 0.880 & 0.113 & 26.52 & 0.809 & 0.215 & 19.67 & 0.832 & 0.145 & 28.67 & 0.894 & 0.102 \\
\midrule
\multicolumn{19}{l}{\textit{Diffusion-based Methods}} \\
DiffUIR & \textbf{32.77} & \textbf{0.981} & \textbf{0.009} & 36.55 & 0.975 & 0.022 & 30.90 & 0.878 & 0.113 & 27.77 & 0.849 & 0.210 & 21.47 & 0.825 & 0.158 & 29.89 & 0.902 & 0.102 \\
\rowcolor{gray!12}
\textbf{Ours (S.S.)}
  & 32.09 & \underline{0.978} & \underline{0.011}
  & \underline{36.74} & \underline{0.976} & \underline{0.015}
  & 29.85 & 0.852 & \textbf{0.084}
  & \underline{29.85} & \underline{0.891} & \textbf{0.095}
  & \underline{23.59} & \underline{0.855} & \textbf{0.091}
  & \underline{30.42} & \underline{0.910} & \best{0.059} \\
\rowcolor{gray!12}
\textbf{Ours (D.S.)}
  & \underline{32.35} & \textbf{0.981} & \underline{0.011}
  & \textbf{37.44} & \textbf{0.980} & \textbf{0.014}
  & \underline{31.44} & \underline{0.884} & 0.133
  & \textbf{30.82} & \textbf{0.911} & \underline{0.131}
  & 23.54 & \textbf{0.866} & 0.113
  & \best{31.12} & \best{0.924} & \underline{0.080} \\
\bottomrule
\end{tabular}
\caption{
\textbf{Extended quantitative comparison.} Comparison with three additional regression-based baselines, two large-scale restoration models, and the diffusion-based DiffUIR. Large-scale models are evaluated with their released weights, and $^{\dagger}$ denotes fine-tuning on our training set. Results are reported as PSNR$\uparrow$ / SSIM$\uparrow$ / LPIPS$\downarrow$.}
\label{tab:app_main_5task_extended}
\end{table*}

\subsection{Controllable Degradation Removal via Degradation Prompts}
\label{sec:controllable_degradation_removal}
DA-FiLM modulates intermediate features through explicit conditioning on degradation prompts, providing a controllable mechanism to guide the model’s restoration behavior. To demonstrate this capability, we train the model exclusively on the single-degradation subset from the CDD-11 dataset, including rain, haze, snow, and low-light effects. This setup highlights the generalization and controllability of FADIR, enabling the model to iteratively remove degradations from composite images, such as low+haze+rain or low+haze+snow, without requiring training on every possible degradation combination. At inference, each pass takes the output of the previous one as its input. As illustrated in \cref{fig:app_cdd11_composite}, conditioning on different degradation prompts allows each specific degradation to be removed sequentially, even without direct training on the composite degraded images.

\subsection{Non-Reference IQA Evaluation}
Since distortion-oriented metrics do not fully reflect perceptual quality, we additionally evaluate MANIQA~\cite{yang2022maniqa}, MUSIQ~\cite{ke2021musiq}, and CLIPIQA~\cite{wang2023exploring}, which score restored images without access to the ground truth. \Cref{tab:app_nriqa} shows that FADIR outperforms DA-RCOT~\cite{tang2025degradation} and DFPIR~\cite{tian2025degradation} on MANIQA and MUSIQ, with comparable CLIPIQA.

\subsection{Extended Quantitative Comparison}
\label{sec:extended_comparison}
\Cref{tab:app_main_5task_extended} compares FADIR with three earlier regression-based baselines, AirNet~\cite{li2022all}, Restormer~\cite{zamir2022restormer}, and IDR~\cite{zhang2023ingredient}, two large-scale models, and the diffusion-based DiffUIR~\cite{DBLP:conf/cvpr/ZhengWYZH024}.

DiffUIR conditions the diffusion process on the degraded input alone (Fig.~1(a) of the main paper). FADIR (D.S.) attains a higher average PSNR (31.12 vs.\ 29.89\,dB) and a lower average LPIPS (0.080 vs.\ 0.102), and FADIR (S.S.) further lowers the average LPIPS to 0.059.
FoundIR~\cite{DBLP:conf/iccv/LiCDTP25} and FAPE-IR~\cite{DBLP:conf/cvpr/LiuXYWCJ26} are evaluated with their released weights and after fine-tuning on our training set (marked $^{\dagger}$). Both perform poorly with their released weights, particularly FoundIR on low-light enhancement and denoising. Fine-tuning improves both, yet FADIR (D.S.) still exceeds the strongest fine-tuned variant by 2.45\,dB in average PSNR. Per task, DiffUIR attains the highest PSNR on dehazing, IDR on denoising, and the fine-tuned FAPE-IR on low-light enhancement, while FADIR attains the best average result on each metric.

We also evaluated SUPIR~\cite{yu2024scaling} as a representative diffusion-based restoration model. However, due to the substantial domain gap between its training data and our benchmark, SUPIR consistently produced results that were inferior to the low-quality inputs across all evaluation metrics. Therefore, we do not include its quantitative results in the comparison table.

% \begin{table}[t]
% \centering
% \small
% \setlength{\tabcolsep}{4pt}
% \begin{tabular}{lcccc}
% \toprule
% \multirow{2}{*}{\textbf{Method}}
%  & \multicolumn{3}{c}{\textbf{Latency (s)}}
%  & \multirow{2}{*}{\textbf{Mem. (MB)}} \\
% \cmidrule(lr){2-4}
%  & \textbf{Pre-proc.} & \textbf{Gen.} & \textbf{Total} & \\
% \midrule
% DA-CLIP & 0.070 & 1.038 & 1.108 & 2648 \\
% Ours    & 0.026 & 1.136 & 1.162 & 1532 \\
% \bottomrule
% \end{tabular}
% \caption{\textbf{Efficiency comparison of IR-SDE--based methods.} Latency (s) is split into pre-processing, generation, and total time. GPU memory is reported in MB.}
% \label{tab:app_complexity}
% \end{table}
\begin{table}[t]
\centering
\small
\setlength{\tabcolsep}{4pt}
\resizebox{\columnwidth}{!}{%
\begin{tabular}{lccccc}
\toprule
\textbf{Method} & \textbf{Params} & \textbf{NFE} & \textbf{TFLOPs} & \textbf{Latency (s)} & \textbf{PSNR$\uparrow$ / LPIPS$\downarrow$} \\
\midrule
\multicolumn{6}{l}{\textit{Regression-based}} \\
AnyIR                & 6M   & 1   & 0.274 & 0.062 & 30.75 / 0.085 \\
PromptIR             & 36M  & 1   & 1.38  & 0.072 & 29.72 / 0.078 \\
DFPIR                & 94M  & 1   & 1.33  & 0.079 & 30.64 / $-$ \\
DA-RCOT              & 50M  & 1   & 2.90  & 0.156 & 30.40 / 0.064 \\
\midrule
\multicolumn{6}{l}{\textit{Diffusion-based}} \\
IR-SDE               & 137M & 100 & 305   & 2.08  & 27.20 / 0.088 \\
DA-CLIP              & 232M & 100 & 113   & 2.25  & 29.07 / 0.073 \\
DiffUIR              & 36M  & 3   & 2.88  & 0.135 & 29.89 / 0.102 \\
FoundIR$^{\dagger}$  & 36M  & 4   & 3.84  & 0.179 & 28.67 / 0.102 \\
FAPE-IR$^{\dagger}$  & 20B  & 1   & 90$^{*}$ & 1.64 & 28.10 / 0.117 \\
\textbf{Ours (D.S.)} & 77M  & 100 & 137   & 1.92  & 31.12 / 0.080 \\
\textbf{Ours (D.S.)} & 77M  & 5   & 7.69  & 0.149 & 31.07 / 0.075 \\
\bottomrule
\end{tabular}
}
\caption{\textbf{Efficiency comparison.} All methods are measured on a single NVIDIA H100 GPU with a $512 \times 512$ input, batch size 1, and bf16 autocast; latency is averaged over 50 runs. PSNR$\uparrow$ / LPIPS$\downarrow$ are averaged over the five tasks; $^{\dagger}$fine-tuned on our training set. $^{*}$Not counted with the same tool as the other entries.}
\label{tab:app_complexity}
\end{table}

\subsection{Runtime Analysis}
\label{sec:runtime_analysis}
\Cref{tab:app_complexity} compares the efficiency of FADIR with regression- and diffusion-based methods. All methods are measured on the same NVIDIA H100 GPU with a $512 \times 512$ input, batch size 1, and bf16 autocast, and latency is averaged over 50 runs. Each diffusion baseline uses the number of sampling steps with which its results in Table~1 of the main paper and \cref{tab:app_main_5task_extended} are obtained.

Among the 100-step SDE-based methods, FADIR has the fewest parameters and the lowest latency, and less than half the FLOPs of IR-SDE. Reducing FADIR to 5 NFE brings its latency (0.149\,s) close to that of few-step diffusion methods such as DiffUIR and FoundIR, while retaining 31.07\,dB, above every compared baseline. FADIR remains slower than one-step regression methods.

\subsection{Additional Qualitative Results and Visualizations}
\begin{figure*}[p]
    \centering
    \includegraphics[width=0.9\textwidth]{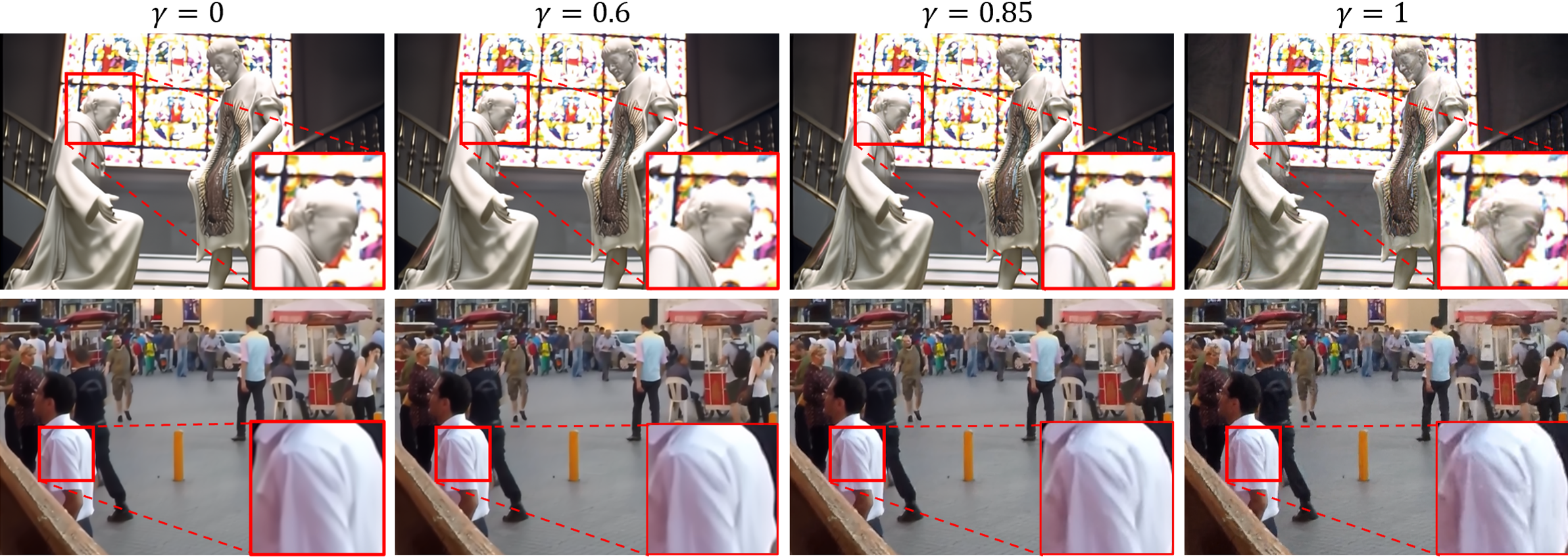}
    \caption{\textbf{Visualization of different noise scales $\gamma$.} Modulating $\gamma$ produces a continuous distortion--perception tradeoff.}
    \label{fig:gamma_tradeoff}
\end{figure*}

\begin{figure*}[p]
    \centering
    \includegraphics[width=0.9\textwidth]{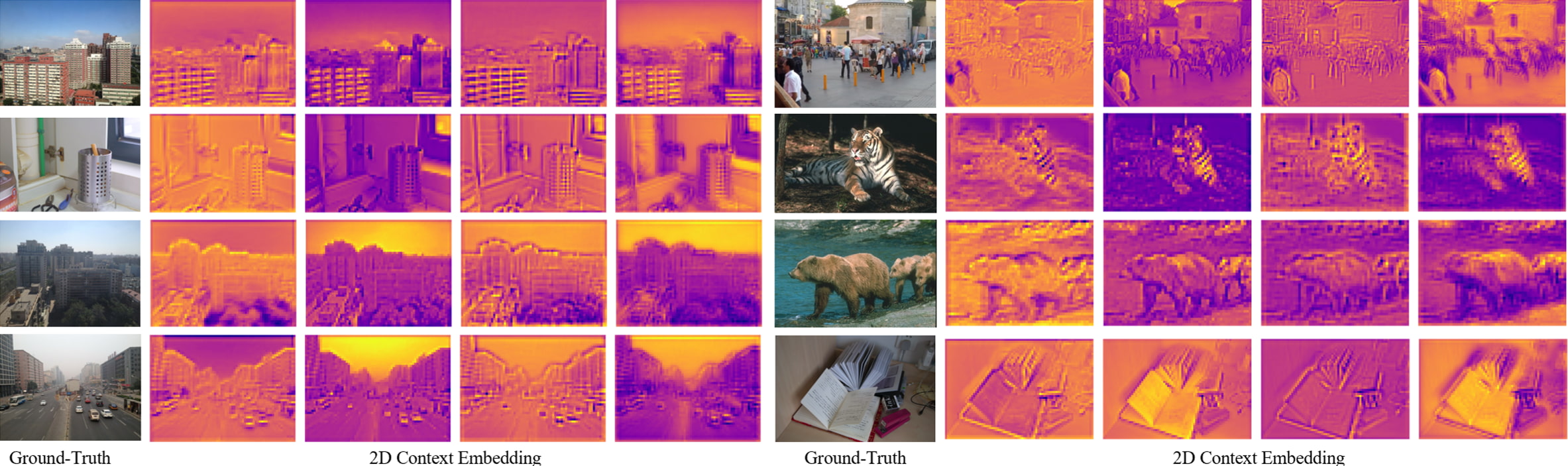}
    \caption{\textbf{Visualization of the local context map.} For each image, we visualize the first four channels of the local context map, each shown as a spatial activation heatmap. Different channels respond to distinct regions, such as foreground objects, background areas, and fine structural details, which the cross-attention mechanism can exploit for selective feature aggregation.}
    \label{fig:2d_emb_visualization}
\end{figure*}

Modulating $\gamma$ traces a continuous path between the two extremes, and \cref{fig:gamma_tradeoff} shows the intermediate settings to be usable operating points rather than a blur between them.
\Cref{fig:2d_emb_visualization} turns to the context embedder: channels of the local map activate selectively on foreground, background, and fine structures, so the spatial stratification that cross-attention exploits is present in the representation itself.
For the global attention map in Fig.~4 of the main paper, the softmax weight of the single token $\mathbf{c}_\mathrm{g}$ is trivially one. We therefore visualize the similarity between $\mathbf{c}_\mathrm{g}$ and each spatial query of $\mathbf{F}_{\mathrm{self}}$ as a proxy for the relevance of each region to the global degradation context.
\Cref{fig:app_qualitative_result} extends the five-task comparison. Under heavy rain our predictions leave fewer residual streaks, and on deblurring they produce sharper edges and contours.

\subsection{Efficiency of Our Regression Restorer}
\begin{figure*}[p]
    \centering
    \includegraphics[width=0.4\linewidth]{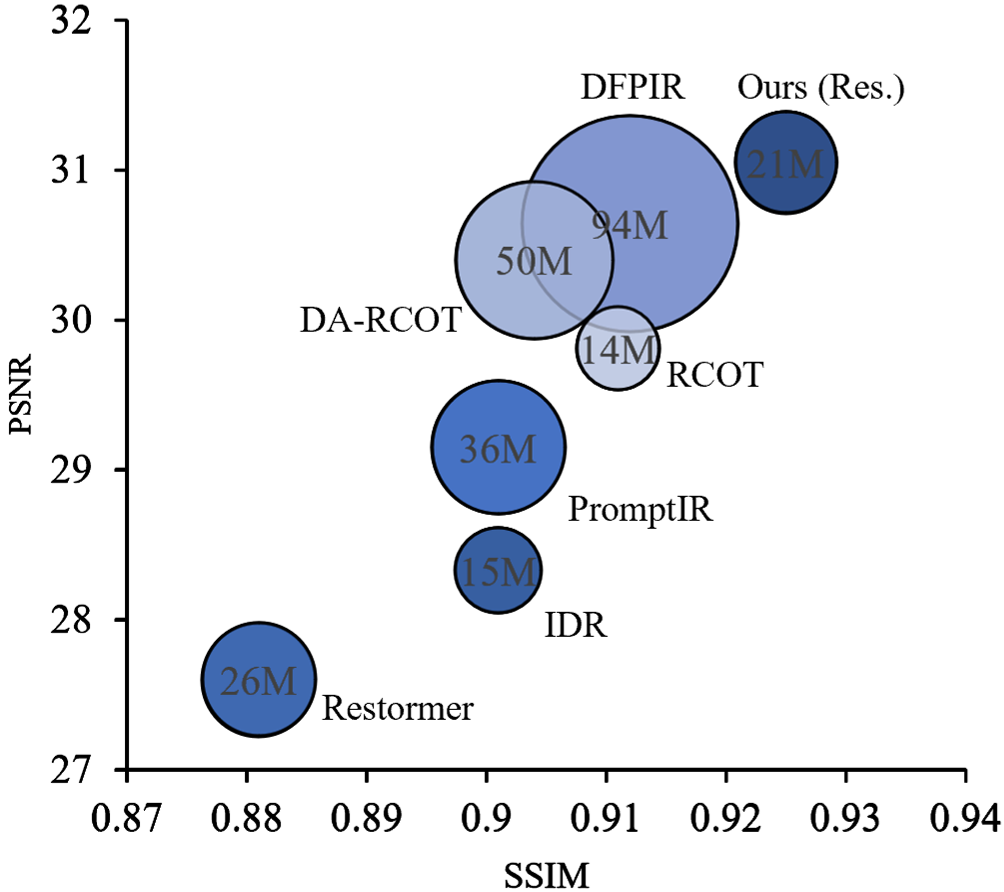}
    \caption{\textbf{Performance vs.\ complexity of regression-based AiOIR methods.} Each point shows a model, with x-axis as SSIM, y-axis as PSNR, and the circle size proportional to the number of parameters.}
    \label{fig:psnr_ssim_param}
\end{figure*}

\begin{figure*}[p]
    \centering
    \includegraphics[width=0.93\linewidth]{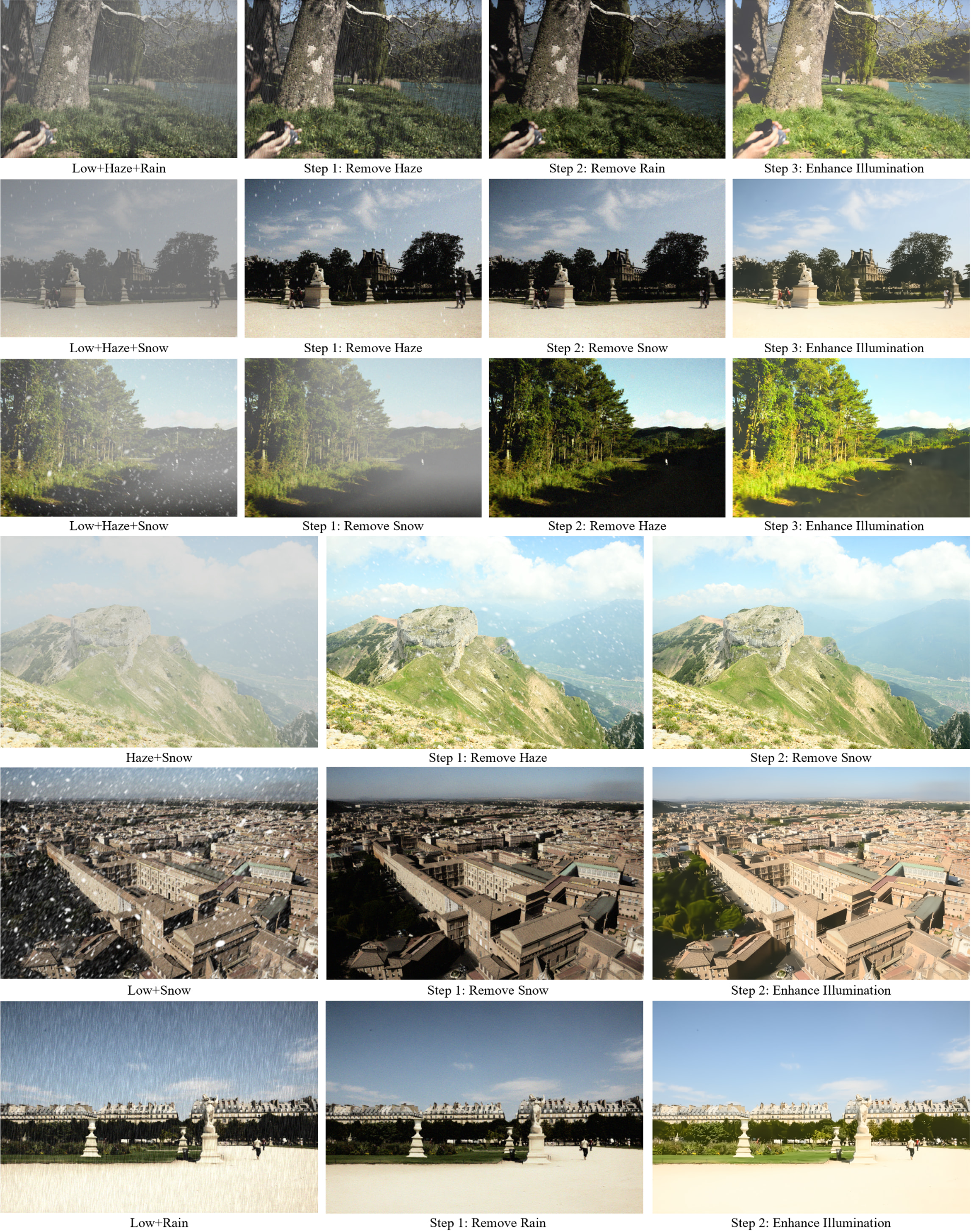}
    \caption{\textbf{Controllable degradation removal via degradation prompts.} The model is trained only on the single-degradation subset of CDD-11 and applied to composite degraded inputs during inference. Conditioning on different degradation prompts allows each degradation to be removed sequentially. \textbf{Zoom in for better view.}}
    \label{fig:app_cdd11_composite}
\end{figure*}

\begin{figure*}[p]
    \centering
    \includegraphics[width=\textwidth]{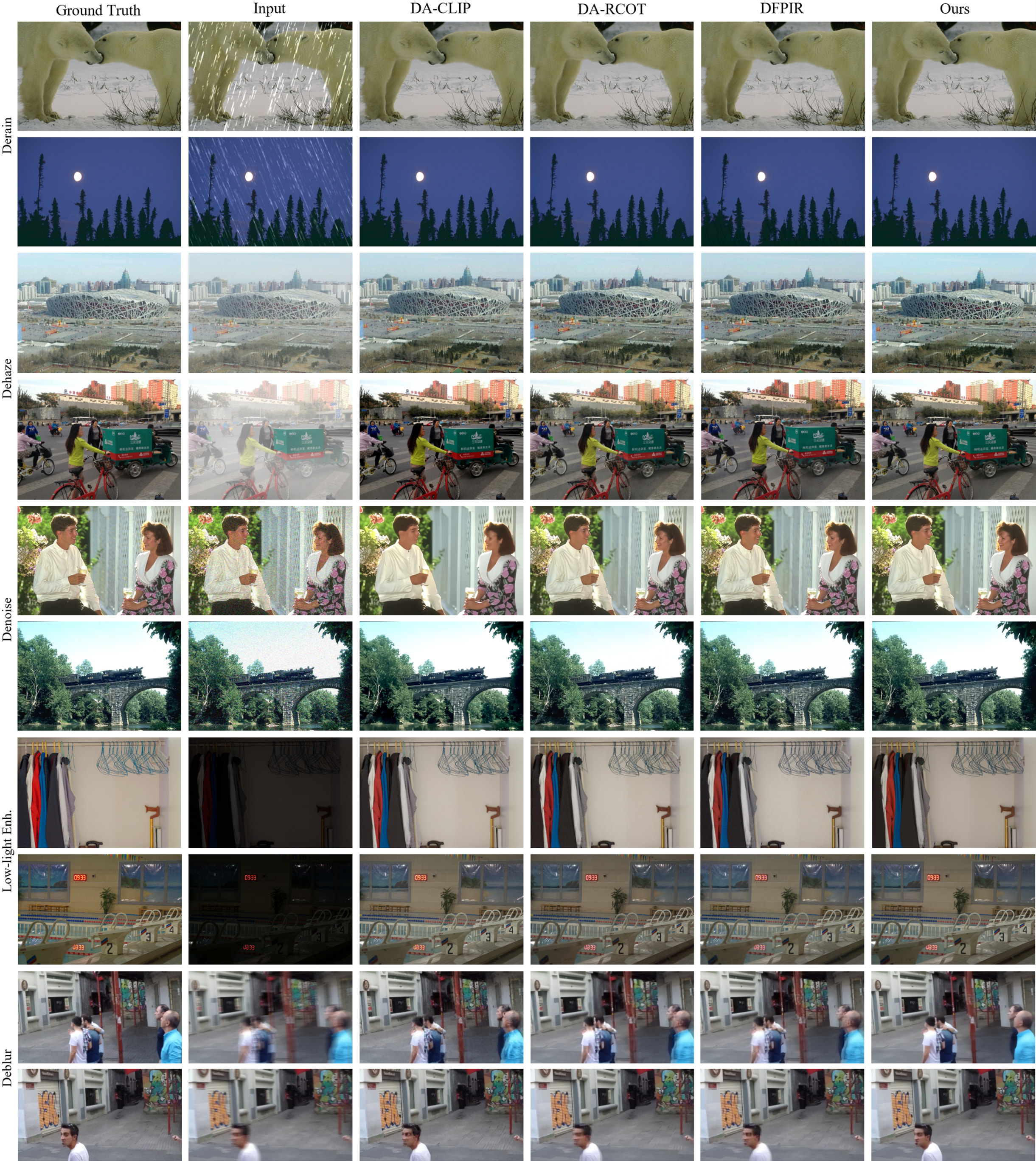}
    \caption{\textbf{More qualitative results.} Comparison with state-of-the-art approaches across the five restoration tasks.}
    \label{fig:app_qualitative_result}
\end{figure*}

As shown in \cref{fig:psnr_ssim_param}, our lightweight U-Net~\cite{ronneberger2015u} backbone yields a restorer with only 21M parameters, well below DFPIR~\cite{tian2025degradation}~(94M), DA-RCOT~\cite{tang2025degradation}~(50M), and PromptIR~\cite{DBLP:journals/corr/abs-2306-13090}~(36M), yet its average PSNR exceeds all of them. Two placement choices account for this, rather than a narrower backbone. DA-FiLM confines degradation conditioning to the encoder via feature-wise linear modulation, so one set of weights covers all five degradations without widening the network; transformer blocks sit only at the coarsest scale, where attention is cheapest and its receptive field already global. The prompts additionally make the restorer controllable, as \cref{sec:controllable_degradation_removal} shows.

\subsection{Robustness to Unreliable Anchors}
\label{sec:anchor_robustness}
Trajectory anchoring pulls every per-step estimate toward the regression prediction $\hat{\mathbf{x}}_R$. A natural concern is that when $\hat{\mathbf{x}}_R$ is inaccurate, for example over-smoothed or containing artifacts, anchoring could propagate its errors into the final output and perform worse than sampling without the anchor. Corollary~3 permits this in principle, since anchoring becomes unprofitable when the regression error aligns with the diffusion estimation error.

To test whether this occurs in practice, we evaluate the cases where the anchor is least reliable. We rank the test images by the quality of the regression prediction and take the worst 10\% under each criterion. \Cref{tab:app_worst10} reports $\Delta$ as the metric with anchoring minus that without anchoring. Even on these subsets, anchoring improves both PSNR and LPIPS. Table~2 of the main paper provides a second stress test at unseen degradation levels, where the restorer tends to over-smooth, and FADIR again attains the best results.

The diffusion process has no explicit mechanism that detects and suppresses an inaccurate anchor. Robustness instead comes from two design choices. First, the degraded input $\mathbf{y}$ is retained as input to the diffusion model, so the estimate $\hat{\mathbf{x}}_t$ is never formed from $\hat{\mathbf{x}}_R$ alone. Second, the anchoring strength is small and fixed, so each step moves the estimate only partially toward $\hat{\mathbf{x}}_R$.

\begin{table}[t]
\centering
\small
\begin{tabular}{lcc}
\toprule
\textbf{Sorting criterion (worst 10\%)} & \textbf{$\Delta$PSNR} & \textbf{$\Delta$LPIPS} \\
\midrule
By regression PSNR  & +0.18\,dB & $-$0.005 \\
By regression LPIPS & +0.19\,dB & $-$0.018 \\
\bottomrule
\end{tabular}
\caption{\textbf{Effect of anchoring on the hardest images for the restorer.} $\Delta$ denotes the metric with anchoring minus that without anchoring.}
\label{tab:app_worst10}
\end{table}

\subsection{Task Dependence of the Sampling Tradeoff}
\label{sec:task_dependence}
In Table~1 of the main paper, the gap between stochastic and deterministic sampling varies considerably across tasks. On dehazing, the two settings are nearly identical in PSNR, SSIM, and LPIPS, whereas on denoising and deblurring stochastic sampling trades a clear loss in PSNR for a clear gain in LPIPS. We explain this variation through the error decomposition of Proposition~1 and the high-frequency content of the LQ input.

By Corollary~1, $\mathcal{E}_{\mathrm{sto}}$ is set by $\gamma$ and the noise schedule of the sampler, independently of how hard the task is. What varies across tasks is $\mathcal{E}_{\mathrm{est}}$, so the PSNR gap between the two settings reflects how large $\mathcal{E}_{\mathrm{sto}}$ is relative to it. Tasks dominated by estimation error (dehazing and low-light enhancement) show small gaps, whereas denoising and deblurring show larger ones.
In LPIPS, the gap depends on how much high-frequency (HF) detail survives in the LQ input. \Cref{tab:app_hf} measures this by the squared correlation between the high-pass components of the LQ and GT images. When the input retains most HF detail, as in dehazing and deraining, both settings produce outputs with nearly the same HF energy. As the input loses HF detail, deterministic outputs become smoother, and stochastic sampling adds HF energy back, which yields the larger LPIPS gains on low-light enhancement, denoising, and deblurring.

\begin{table}[t]
\centering
\small
\begin{tabular}{lcc}
\toprule
\textbf{Task} & \textbf{LQ--GT HF coherence} & \textbf{HF energy (D.S.\ / S.S.)} \\
\midrule
Dehaze    & 0.99 & 1.08 / 1.09 ($+$0.01) \\
Derain    & 0.79 & 0.98 / 0.99 ($+$0.01) \\
Low-light & 0.50 & 0.75 / 0.83 ($+$0.08) \\
Denoise   & 0.41 & 0.69 / 0.83 ($+$0.14) \\
Deblur    & 0.18 & 0.35 / 0.57 ($+$0.22) \\
\bottomrule
\end{tabular}
\caption{\textbf{High-frequency content of inputs and outputs.} HF coherence measures how much of the GT's high-frequency detail the LQ input retains ($0.25\le|f|<0.5$ cycles/pixel, luma). HF energy is relative to the GT (1 = matched), with the S.S.\ gain in parentheses.}
\label{tab:app_hf}
\end{table}

\section{Limitations and Future Work}
\label{sec:limitations}
At the default 100 steps, the generative stage dominates the total runtime (\cref{tab:app_complexity}). Reducing the sampler to 5 NFE already retains most of the fidelity at a fraction of the latency; further acceleration through few-step samplers or distillation, while keeping $\gamma$ adjustable at inference, remains future work.
In addition, the regression restorer and the diffusion stage are trained on paired data, so FADIR, like other supervised all-in-one methods, does not directly apply to degradations for which paired data are unavailable. 
Finally, Remark~2 indicates that the optimal $\rho$ varies with the reliability of the diffusion estimate, which favors stronger anchoring for denoising; adapting the anchoring strength per degradation type is a natural extension.

\section{Related Work}
\label{sec:related_work}
\paragraph{All-in-one image restoration.}
Regression-based all-in-one methods learn degradation-adaptive processing within a single network. PromptIR~\cite{DBLP:journals/corr/abs-2306-13090} injects learnable degradation prompts, AdaIR~\cite{DBLP:conf/iclr/0001ZKKSK25} mines and modulates frequency information, and DFPIR~\cite{tian2025degradation} perturbs channels and attention under degradation guidance. FoundIR~\cite{DBLP:conf/iccv/LiCDTP25} instead scales training data to the million level to build a foundation model for restoration. These methods improve the restorer itself. The contribution of FADIR lies on the diffusion side: its restorer follows the prompt-based paradigm and serves as a fidelity reference, and the error decomposition of Proposition~1 governs how this reference enters diffusion sampling. Adaptive feature processing as in AdaIR and DFPIR is therefore orthogonal to our conditioning and anchoring mechanisms.

\paragraph{Conditioning in diffusion-based restoration.}
Following the taxonomy of Fig.~1 in the main paper, LQ-conditioned methods such as IR-SDE~\cite{luo2023image}, DA-CLIP~\cite{luo2023controlling}, and DiffUIR~\cite{DBLP:conf/cvpr/ZhengWYZH024} drive the diffusion process from the degraded input alone; DiffUIR additionally employs strong condition guidance and a shared-distribution formulation. ResShift~\cite{DBLP:conf/nips/YueWL23} shifts the residual between LQ and HQ images, and SeeSR~\cite{DBLP:conf/cvpr/WuYSZ0Z24} conditions on semantic prompts extracted from the LQ image; neither uses a regression reference. DiffBIR~\cite{lin2024diffbir} cascades a regression module and conditions diffusion solely on its output, so detail discarded by the first stage cannot be recovered. FAPE-IR~\cite{DBLP:conf/cvpr/LiuXYWCJ26} introduces a frequency-aware planning-and-execution framework for all-in-one restoration. FADIR keeps $\mathbf{y}$ as the diffusion input and uses the regression prediction both as context and as a per-step anchor, each tied to a term of Proposition~1.

\paragraph{Controllable fidelity--perception tradeoff.}
DiffBIR exposes an inference-time tradeoff by tuning gradient guidance toward its regression output, and PiSASR~\cite{DBLP:conf/cvpr/SunW0LY025} trains two LoRA modules for pixel-level and semantic-level objectives whose weights are adjusted at inference. An inference-time control alone is therefore not new. What FADIR contributes is the decomposition that assigns the noise scale $\gamma$ to the stochastic term and context and anchoring to the estimation term. Under this decomposition, a single trained model, without additional trained modules, spans both the distortion and the perception ends of the tradeoff, and any intermediate point is reached through $\gamma$ alone.

\end{document}